\documentclass{article}
\usepackage{iclr2027_conference,times}
\usepackage[T1,OT1]{fontenc}

\usepackage{amsmath,amsfonts}
\newcommand{\Secref}[1]{Section~\ref{#1}}

\usepackage[hidelinks]{hyperref}
\usepackage{url}

\usepackage{graphicx}
\usepackage{booktabs}
\usepackage{array}
\usepackage{placeins}
\newcolumntype{L}[1]{>{\raggedright\arraybackslash}p{#1}}
\usepackage{longtable}

\usepackage{tikz}
\usepackage{wrapfig}
\usepackage{tcolorbox}
\tcbuselibrary{breakable}
\usetikzlibrary{arrows.meta}
\usepackage{xcolor}
\definecolor{gaincolor}{HTML}{1A7F37}
\newcommand{\gain}[1]{\textcolor{gaincolor}{#1}}

\graphicspath{{figures/}{appendix/figures/}}

\title{Recursive Inference for Test-Time Compute Allocation in Time-Series Foundation Models}

\author{Hui Chen$^{1,*}$ \qquad Shen Xu$^{2,*}$ \qquad Vikas Singh$^{1}$}
\iclrfinalcopy
\begin{document}

\maketitle
\begingroup
\begin{NoHyper}
\renewcommand{\thefootnote}{}
\footnotetext{\textsuperscript{1}University of Wisconsin--Madison. \textsuperscript{2}Peking University.\\
\textsuperscript{*}Equal contribution. Hui Chen: {\scriptsize\fontfamily{cmtt}\selectfont <hchen795@wisc.edu>}. Correspondence: Shen Xu {\scriptsize\fontfamily{cmtt}\selectfont <xs-psych@stu.pku.edu.cn>}.}
\end{NoHyper}
\endgroup

\begin{abstract}
Pretrained time-series foundation models typically execute the same sequence of blocks once, independent of what the forecasting task is.
But different tasks may benefit from spending additional computation, possibly at different locations within a frozen model.
We investigate here how a limited inference budget can be allocated to improve forecasting without updating model parameters.
We define compute programs that revisit selected consecutive blocks, control the number and size of repeated updates, and specify which token representations are modified.
Their compute cost is known in advance, but their forecasting benefit must be measured.
Recursive inference uses a reasoning model to propose programs, evaluate their effects on historical forecasting windows, and revise subsequent proposals using the measured results.
Later held-out windows can determine whether a program should be deployed, after which it will remain fixed throughout testing.
We find that this simple idea, across 56 tasks from 14 datasets, reduces test MSE by 4.02\% on average,
at only 1.28 times the baseline encoder-block evaluations per forecast.

\end{abstract}

\suppressfloats[t]
\begin{figure}[t]
\centering
\includegraphics[width=0.93\textwidth]{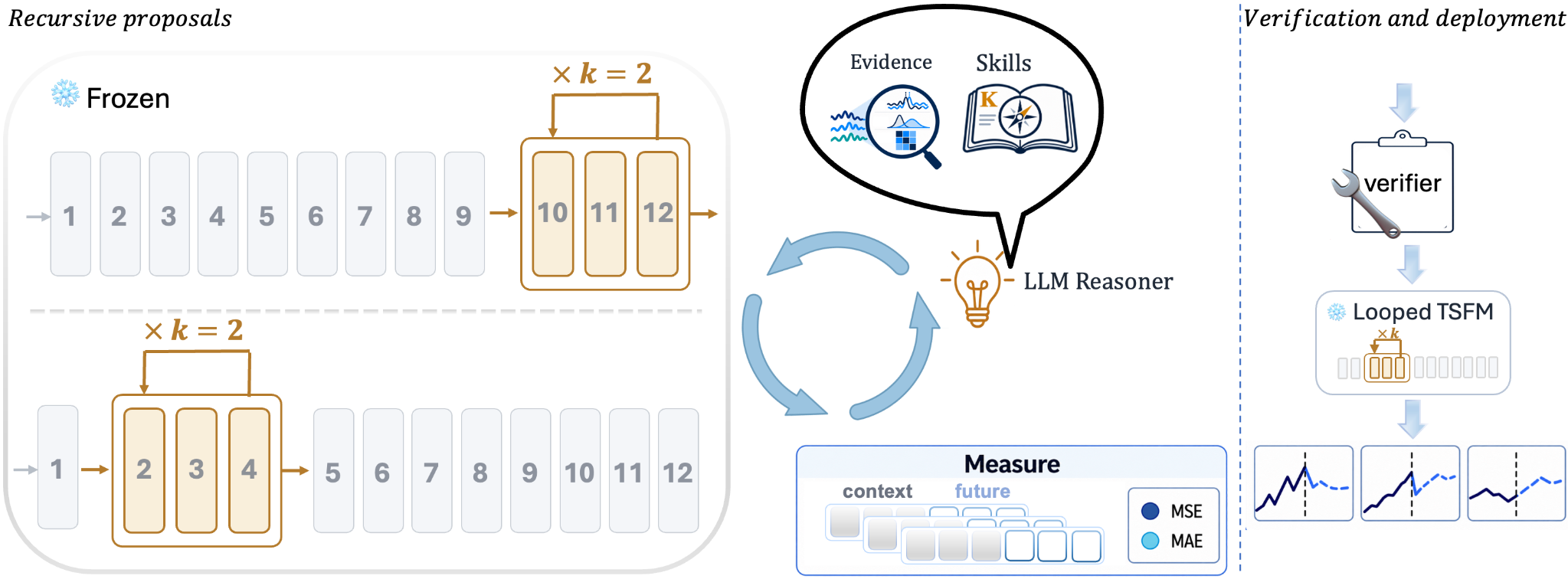}
\caption{Overview of recursive inference. (Left) Recursive proposals: a
reasoning model proposes and revises compute programs for a frozen forecaster.
(Right) Verification and deployment.}
\label{fig:overview}
\vspace{-14pt}
\end{figure}

\section{Introduction}
\label{sec:introduction}

Let us consider two settings in which pretrained time-series foundation models \citep{ansari2024chronos,das2024decoder,woo2024unified,ansari2025chronos} are already being used or evaluated on real operational data.
A company (e.g., Decathlon) can use a model like Chronos-2
to forecast weekly sales across thousands of products. This
information can be used both for replenishment over twelve weeks
and for planning over a full year \citep{bruned2026decathlon}.
We know that ski-gloves and surfboards follow different seasonal patterns. The year-long forecast must
figure out how to carry those patterns much farther forward.
Now, let us consider a different temporal scale.
Time-series models like Chronos-2 are also
being evaluated on
fifteen-minute measurements from 200 real electricity feeders \citep{kaas2026probabilisticlowvoltagepeakload}.
Local demand and solar generation often change net-load within hours.
This produces peaks and fluctuations against the usual daily pattern. The two settings put very different demands on what a model digests from the observed history.

The differences discussed
above affect the inputs as well as the requested forecast horizon.
But how this data is routed through the model is almost always {\em unchanged}.
For example, each encoder block is applied once in a prescribed order.
The specific setting of whether the model is
following demand across seasons
or responding to changes in local electricity load makes no difference. But now suppose we could give the frozen model a modest additional
inference budget \citep{snell2025scalingtesttimecompute}. And give it the flexibility to
spend it on selected parts of the data-processing route.
For example, historical windows from each task could
let us try those choices where the values in intervals outside
the window are already known.
We could then check which use of the extra compute
helps before choosing how to run the model on later forecasts \citep{tashman2000outofsample}.
The main question is how much unharvested flexibility is already present in the model's learned blocks.

The general principle outlined above is known to work well.
Several existing proposals suggest different ways to distribute compute. Recurrent networks can learn how many steps to take \citep{graves2016adaptive}. Shared transformations refine representations through repeated application \citep{dehghani2019universal,yang2024looped,geiping2025scaling}. Pretrained language-model layers can be skipped or revisited at inference time \citep{sun2025painters,li2026polar,kapl2026growing}.
If we consider applying this principle
to time-series foundation models, we can
take a consecutive group of frozen blocks and allow it to act again on the representation it produced.
A damped update can control the size of each step.
We can also go beyond layer depth. In Chronos-2 \citep{ansari2025chronos}, the observed context and the future occupy separate token positions. With a forecast-token-only update, repeated computation can revise the forecast-token representations while the context tokens return to their usual states.
The choice of blocks, number and size of steps, and representations written back gives us ``compute programs'' whose cost, in encoder-block evaluations per forecast, is known in advance. Their effect on forecast error has to be learned from the task.

Thinking of these choices as compute programs gives us something meaningful to test.
A program provides us a specific change to the frozen forecaster and its cost. In this way, we can compare several such programs on the same historical windows. The non-trivial step comes after those measurements are available. Suppose widening the repeated block group improves squared error but worsens absolute error, while reducing the update size moves the two errors in the opposite ways.
We can try the wider group with the smaller update.
But we should also consider whether either gain holds across the historical windows or comes from only a few forecasts.
With room to test only a small number of programs, we need to interpret these responses and decide which change is worth attempting next. This resembles neural architecture search \citep{elsken2019neuralarchitecturesearch} over the execution paths of a frozen forecasting model, but
with a reasoning model using measured forecasting outcomes to choose which program to test next \citep{yang2024opro,liu2024llambo,romeraparedes2024mathematicaldiscoveries}.
Given a description of the task and the results of earlier trials, it must propose a program with an expected effect and revise its proposals as new results arrive.
We call this process {\em recursive inference}.
Later windows determine whether a candidate should be ``deployed'', and then, one program remains fixed throughout the test period.

\textbf{This paper.}
To summarize, the usual forward pass through a pretrained model is one way of using the transformations that the model has learned. In our experiments, useful extra compute
does not always belong to the same part of Chronos-2. Many selected programs can revisit the final blocks. On the other hand, depending on the task, other successful programs return to blocks near the input.
All of these forecasts come from the same frozen checkpoint, with the execution chosen separately for each forecasting task.
Specifically, the paper makes the following {\bf contributions.}
We view the execution of a pretrained forecaster as a
simple task-level search problem. Compute programs specify which frozen blocks to revisit and which token representations to update. Recursive inference uses task information and measured forecasting errors to guide an external reasoning model's next proposals. And later windows decide whether a proposed program should be used. Across 56 tasks from 14 datasets, this procedure reduces test MSE by 4.02\% on average at 1.28 times the baseline encoder-block evaluations per forecast during deployment. The 51 tasks that depart from standard inference select 37 distinct programs. Not surprisingly, we find that giving the reasoner measured responses also improves the programs it proposes in later rounds.

\section{Compute Programs for a Frozen Forecasting Model}
\label{sec:compute-programs}

Consider a forecasting task $\tau$ defined by a dataset and a forecast
horizon $H$. At a forecast origin $t$, the model receives a history of $C$
series, each of length $L$, written as
$\mathbf X_t\in\mathbb R^{C\times L}$.
Its target is simply the next $H$
values of those series, $\mathbf Y_t\in\mathbb R^{C\times H}$.
Before any encoder block is applied, a Chronos-2 type model turns the observed history
and the requested future horizon into a sequence of token representations.
Some token positions are for the observed context and others for the
future. Then, a stack of encoder blocks processes this sequence. A prediction
head then reads the future-token representations to generate the forecast.

Let us write $\mathrm{tok}_H$ for the initial token preparation and
$\mathrm{head}$ for the prediction head. We can express the computation as
\[
f_\theta(\,\cdot\,;H)
=
\mathrm{head}\circ B_D\circ\cdots\circ B_1\circ\mathrm{tok}_H.
\]
Here $B_1,\ldots,B_D$ are the encoder blocks whose execution we will
vary. But their parameters, together with those of the token preparation and
prediction head, will remain fixed.
In general, during inference, we apply
each block
once in order. We will call this execution \emph{Base}. For a model with $D$
blocks, Base simply requires $D$ encoder-block evaluations per forecast window.

\subsection{Revisit a window of blocks}
\label{sec:revisiting-blocks}

Let us say we are offered a choice of where to spend additional compute.
We can select a consecutive window $B_a,\ldots,B_b$ and write
$F=B_b\circ\cdots\circ B_a$ for the corresponding transformation.
Let $x$ be the representation entering this window. In the ordinary
forward pass, $F$ acts on $x$ {\em once}. Its output then continues through the remaining blocks. We will allow this same window to act more than
once before the representation moves forward.
The blocks before $B_a$ and
after $B_b$ still run once.

We can check how the output of one application becomes the
input to the next. We will use a damped update. If the window is evaluated
$k$ times, its successive representations are
\begin{equation}
z^{(0)}=x,\qquad
z^{(j+1)}
=
z^{(j)}+\alpha\bigl(F(z^{(j)})-z^{(j)}\bigr),
\qquad j=0,\ldots,k-1.
\label{eq:damped}
\end{equation}

\begin{wrapfigure}{r}{0.45\textwidth}
\centering
\makebox[\linewidth][l]{\rlap{\includegraphics[width=\linewidth]{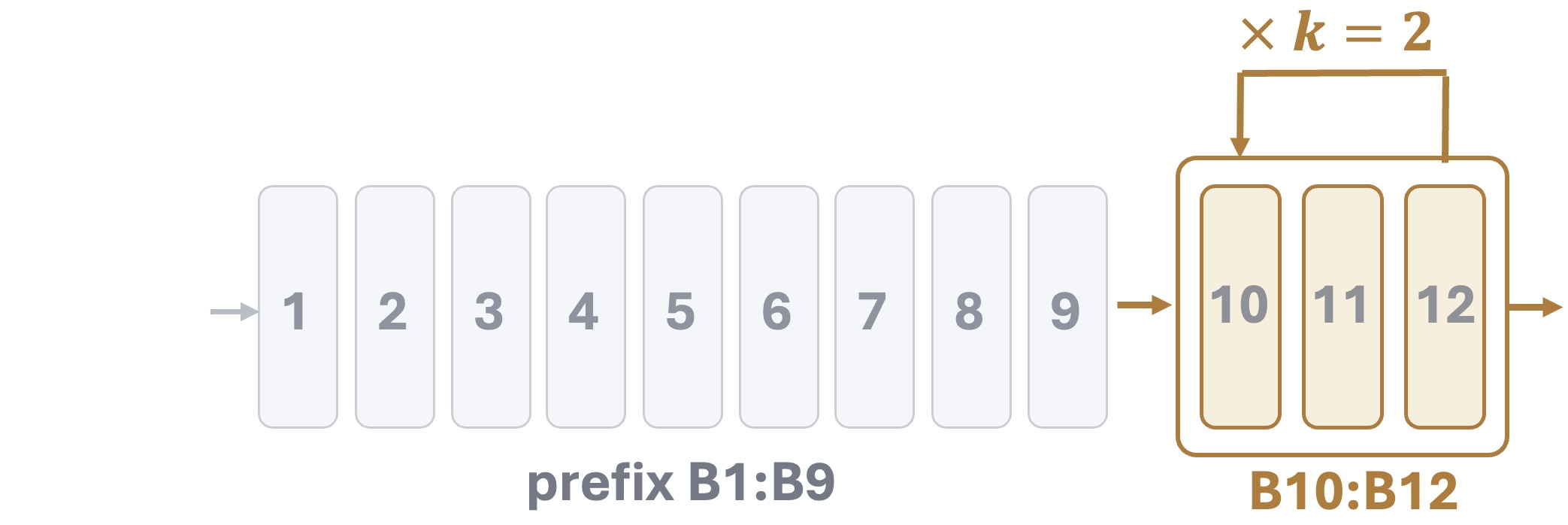}}\rlap{\raisebox{21bp}{\color{white}\rule{24.02bp}{6.7bp}}}\rlap{\raisebox{24.5bp}{\color{white}\rule{24.85bp}{3.2bp}}}\rlap{\raisebox{21bp}{\color{white}\rule{24.85bp}{2.97bp}}}\makebox[22.95bp][r]{\raisebox{22.55bp}{\fontfamily{phv}\bfseries\fontsize{6.2bp}{7bp}\selectfont Input}}}
\caption{Revisiting a selected block window. After $B_1{:}B_9$ run once, the
window $B_{10}{:}B_{12}$ is evaluated twice ($k=2$).
This raises the cost from 12 block evaluations (Base) to 15.}
\label{fig:window-reuse}
\end{wrapfigure}
Here, $\alpha\in(0,1]$ simply controls the size of each update. The first
evaluation of $F$ is the one already present in the ordinary forward
pass. Thus $k$ counts all evaluations of the selected window, including
the first one. When $k=1$ and $\alpha=1$, the result is $F(x)$ and the
forecaster runs exactly as Base. With more evaluations, $F$ acts on
a representation based on its earlier output. A smaller $\alpha$
reduces the size of each change. Figure~\ref{fig:window-reuse} shows the case $k=2$.

There are existing ideas
suggesting the value of reusing transformations to refine a representation
over several steps \citep{dehghani2019universal}. Work on pretrained language
models has also evaluated executions that revisit selected layers
\citep{li2026polar}. Here, the window is chosen for a
forecasting task. Its location is relevant  because an additional application
near the input acts on a different representation from one near the output.
The step size is also important.
Even with the same window and
the same number of evaluations, it can
change how far the representation moves
at each step. We can therefore compare executions that spend equal compute
in different parts of the forecaster or alternatively, make different updates at the same
location.

\subsection{Controlling what the repeat computation will change}
\label{sec:token-scope}

A block window also acts on token positions with different roles. For example, in
Chronos-2 \citep{ansari2025chronos} and similar models, some positions represent the observed
context, while future positions carry the representations from which the
forecast is produced. On an additional pass, we can keep the newly computed representations
at every token position, or only at the future positions. We express
this choice with a binary mask $\mathbf u$. A one writes the new representation back, and a zero keeps the representation from the ordinary first pass. An all-token update uses ones everywhere. A forecast-token-only update uses ones at future
positions and zeros at context positions.

\noindent\textbf{First pass and the context.} The first pass through the selected window is important. It evaluates
$F(x)$ on the full sequence, similar to the ordinary forecaster.
Specifically, the context tokens receive their usual update. Denote that
output by $c=F(x)$. The forecast-token-only mask is used from the second pass onward. Before each of those passes, the context positions
are set to a chosen reference. The reference can be their values in $x$,
before the window, or their values in $c$, after its ordinary pass. The
future positions retain their current values. The resulting \emph{full}
sequence is passed through $F$. We will write back the updated future positions
and return the context positions to their ordinary values in $c$ before
execution leaves the window.

\begin{wrapfigure}{r}{0.44\textwidth}
\centering
\includegraphics[width=\linewidth]{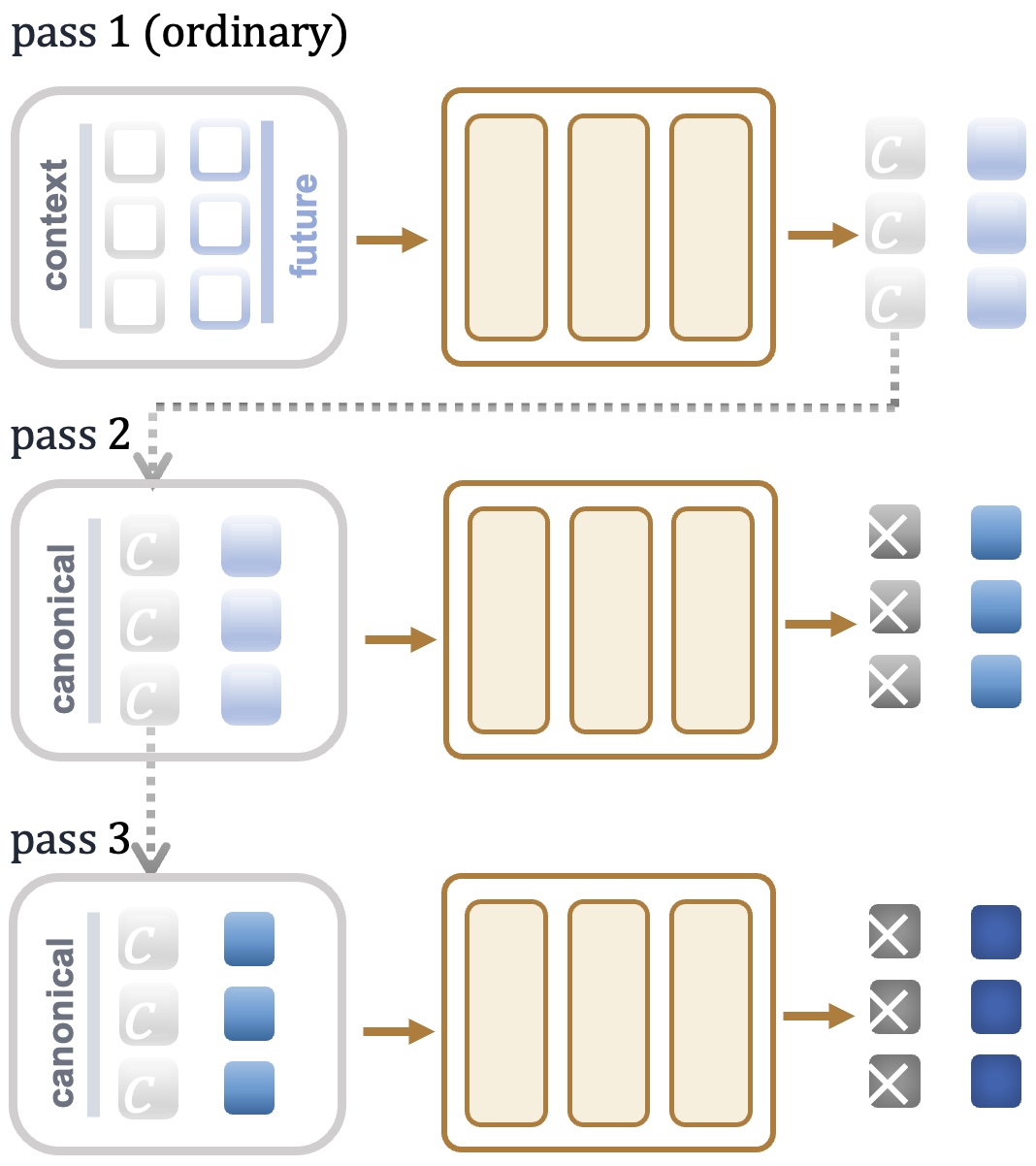}
\caption{Forecast-token-only write-back with \mbox{$k=3$}. After pass~1 gives
\mbox{$c=F(x)$}, each later pass resets the context to the canonical reference
\mbox{$r=c$} (dotted arrows) and writes back only the future tokens (blue). The new context outputs ($\times$)
are discarded.}
\label{fig:token-writeback}
\end{wrapfigure}
Observe that on each additional pass, $F$ still processes the context and future
tokens together (Figure~\ref{fig:token-writeback}). The reference determines which context representation
enters that pass, and the mask determines which resulting token states
are kept. This is relevant because context tokens can influence the future
tokens inside $F$ (even when their newly computed states are discarded).
So, if we change the reference or the mask, it can change the forecast
without changing the number of block evaluations. We measure the effect of these choices on historical windows.

\noindent\textbf{Specifying the program.} We call one such specification a \emph{compute program} $p$. It records the
window $[a,b]$, the number of steps $k$, the step size $\alpha$, and which
token positions are written back. A forecast-token-only program also records
its context reference. Executing $p$ replaces the ordinary sequence of
blocks with an execution $\Phi_p$, giving
\begin{equation}
f_\theta^p(\,\cdot\,;H)
=
\mathrm{head}\circ\Phi_p\circ\mathrm{tok}_H.
\end{equation}
It is important to point out that all of these programs use the same parameters $\theta$. Base is included
as the program that runs every block {\em once} without changing its output.
Notice that the block-evaluation cost of the damped programs is known before any
forecast is evaluated. If the chosen window has width $w=b-a+1$, its first
evaluation is already included in the $D$ evaluations of Base. Each
additional step costs another $w$ evaluations. So,
\begin{equation}
\kappa(p)=D+(k-1)(b-a+1).
\label{eq:program-cost}
\end{equation}
For example, Chronos-2 has $D=12$ encoder blocks. Revisiting blocks
$B_{10}$ through $B_{12}$ for two steps costs $15$ block evaluations per
forecast window, compared with $12$ for Base. Revisiting a three-block
window much earlier in the model has the same count. Changing $\alpha$ or
the token update at either location also leaves this count unchanged.
Those changes can still produce different forecasts.

The search space of programs can additionally express skipped blocks and methods that
evaluate a window several times within a step. We explain these extensions
in Appendix~\ref{app:implementation}. The programs discussed here use the damped update above and do not skip blocks. So, their costs
follow (\ref{eq:program-cost}). We will limit admissible
programs by a maximum number of block evaluations per forecast.

\section{Recursive Inference: Choosing a Compute Program}
\label{sec:method}

The cost of a compute program can be calculated before we run it,
but its effect on a forecasting task cannot. A wider block window might
improve one horizon and worsen another. A smaller step might correct an
occasional large error while making the usual forecast slightly worse.
The possible programs also exceed the trials we can afford for each
task. So, we use completed forecasting windows to decide what to
test next. After those trials, later windows help check if any of
the resulting programs should be used (Figure~\ref{fig:overview}).

\subsection{Choosing the first programs}
\label{sec:skill}

For each task, we split the series into training, verification and
test segments in chronological order. The task summaries and measured
responses shown to the reasoner come from the training segment.

\noindent\textbf{Model guidance and task evidence.} The first proposals have to be made before we know how this particular
task responds to repeated blocks. We give the reasoner {\bf two} sources of
guidance. The first is a fixed text about the frozen forecaster, which
we call the \emph{skill} and denote by $\mathcal K$. It explains the
meaning and cost of the program controls introduced in \S\ref{sec:compute-programs}. It also gives conditional advice
about useful comparisons. For Chronos-2, this includes trying a
limited update in the later encoder blocks, while testing at least one
alternative elsewhere in the network. It advises the reasoner to
compare window widths, step sizes and token updates through trials
whose differences can be identified. The skill is the same for every
task and every round. Appendix~\ref{app:skill} describes more details.

The second source is a short summary $e_\tau$ of the task's training data.
It describes temporal dependence, changes in level or volatility, and
structure shared across channels. For instance, a change in recent
volatility may make a shallower or narrower repeated window worth
testing. Neither this summary nor the skill assigns a program to the
task. They help the reasoner choose initial comparisons whose outcomes
can be measured. This type of a small evaluation budget is also used
in sequential model selection \citep{snoek2012practicalbayesianoptimization}.
And naturally, searching over specified network executions also has a connection to
architecture search \citep{elsken2019neuralarchitecturesearch}.

We use three rounds, with at most six proposals per task in each round.
So, no task requires more than 18 proposed program evaluations. The
first round includes contrasts such as a narrow versus a wider block
window or two step sizes at the same location. At least one proposal
tests a region outside the skill's favored late blocks. A mechanical
check rejects programs that violate the allowed controls or the
block-evaluation budget.

\noindent\textbf{Using four horizons in one session.} One reasoner session serves the four horizons of a dataset. It can see
their task summaries and, in later rounds, the measured responses for
all four horizons. A proposed program is still evaluated for its
specified dataset and horizon. Each horizon will also receive its own
deployment decision. In our code, the shared session is
resumed across rounds, giving three reasoner calls per dataset.
Appendix~\ref{app:interaction} details the inputs and outputs of those calls.

\subsection{Revising programs from measured forecasts}
\label{sec:loop}

Every proposal contains a program $p$ and a rationale $h_p$. The rationale states the expected change in forecasting error, the observations motivating it, and an observation that
would count against it. In later rounds, the reasoner should name the earlier measured program it revises. It compares that
parent with relevant alternatives and explains what the next trial
will resolve. Where possible, it changes one program control and
keeps the others fixed, so its response is easier to interpret.

\noindent\textbf{Returns from each trial.} For each proposed program, we run the frozen forecaster on up to 16 non-overlapping training windows at evenly spaced origins. Their
future values are already known. Base is run once on those same
windows for each task, and its forecasts are reused across proposals.
A pooled MSE
improvement by itself can be less informative. The gain may
hold across the training period, or it may come largely from one
window with an unusually large error. MSE and MAE may also move in
different directions. We therefore return a response with four groups
of measurements:
\begin{equation}
\rho_p=
\bigl(
\rho_p^{\mathrm{eff}},
\rho_p^{\mathrm{agr}},
\rho_p^{\mathrm{sup}},
\rho_p^{\mathrm{con}}
\bigr).
\label{eq:evidence}
\end{equation}
The first group gives the pooled effect on MSE and MAE. The second
shows how the two errors move on each window. The third describes
support across windows, including the fraction improved, the worst
degradation, and the results in the earlier and later parts of the
training segment. The fourth shows how much of the total gain comes
from a few windows, including the result after removing the window
with the largest gain. The exact statistics are listed in
Appendix~\ref{app:interaction}. The reasoner also receives a summary
of the candidate pool, including how many programs lower each error
and how similar their window-level responses are.

The reasoner uses these measurements to prepare another set of trials.
Let $d$ denote a dataset, and let $\mathcal T_d$ contain its four
forecasting tasks, one for each horizon. In round $r$, the shared
reasoner session proposes a batch $\mathcal P_{r,d}$ of task-labeled
programs $(\tau,p)$. The history $\mathcal H_{r-1,d}$ contains earlier
proposals and their measured training responses across all four
horizons. We write the next proposal step as
\begin{equation}
\mathcal P_{r,d}
=
\mathcal A\bigl(
\mathcal K,
\{e_\tau\}_{\tau\in\mathcal T_d},
\mathcal H_{r-1,d}
\bigr).
\label{eq:allocation}
\end{equation}
Here $\mathcal A$ is the reasoning model's proposal procedure. After
the programs in round $r$ have been evaluated, we add each
$(\tau,p)$, its rationale $h_{\tau,p}$, and its measured response
$\rho_{\tau,p}$ to $\mathcal H_{r,d}$. For a single fixed task, these
are the $h_p$ and $\rho_p$ used above. The next round can use results
from all four horizons, while each program is evaluated for its own
task. Pairing language-model proposals with external
evaluation is also used in program search
\citep{romeraparedes2024mathematicaldiscoveries}.

Figure~\ref{fig:trajectory} in Appendix~\ref{app:interaction} shows what a
revision looks like on one
task. For ZafNoo at horizon $H=336$, repeating blocks $B_{11}$ through
$B_{12}$ with $\alpha=0.5$ gives training MSE and MAE ratios of
$0.943$ and $0.986$. One later trial keeps the blocks and reduces
$\alpha$ to $0.35$. Its MAE ratio improves to $0.981$, while its MSE
ratio rises to $0.953$. Another trial retains $\alpha=0.5$ and widens
the window to $B_{10}$ through $B_{12}$. Its MSE ratio falls to
$0.941$, but its MAE ratio rises above Base to $1.003$. The next
proposal combines the wider window with the smaller step. That
combination has to be run, since neither earlier measurement tells us
how the two changes will interact. It gives an MSE ratio of $0.941$
and an MAE ratio of $0.980$ on the training windows. The example shows
the role of the reasoner: it uses the measured response to one change
to decide which combination is worth testing next. The training
result alone does not decide deployment.

\subsection{Verification and deployment}
\label{sec:verification}

The proposed programs have been chosen and revised using the training
windows. Selecting the one with the lowest training error would use
those windows a second time to judge proposals tailored to them. We
close the candidate pool after the third round and check candidates
on later verification windows. Their target intervals lie after the
training segment and before the test segment. Verification results
are never returned to the reasoner.

\noindent\textbf{Checking candidates on later windows.} Verification uses up to 12 non-overlapping windows. When a shorter
verification segment supplies fewer than four such windows, we use
four evenly spaced overlapping windows. The admission conditions are
fixed in advance. Under the strict conditions, a candidate must have
a pooled MSE ratio below $1$ and an MAE ratio no greater than $1.01$.
It must lower MSE on at least $60\%$ of the verification windows, and
its worst per-window MSE ratio must be no greater than $1.10$. At
least four windows are required. If no program meets these conditions,
a relaxed check retains the pooled MSE, MAE and minimum-window
requirements while dropping the support and worst-window limits.
Appendix~\ref{app:implementation} gives the full verification rule.

Candidates are considered in batches of four, ordered by their
training MSE. Within each tier, verification stops at the first batch
containing an admissible candidate. We select the admitted program
in that batch with the lowest verification MSE, using MAE and then
the program key to break ties. If neither tier admits a candidate,
the task keeps Base. The resulting choice $\hat p_\tau$ is fixed for the entire test period of task $\tau$. The reasoner makes no further proposals from test
outcomes.

\noindent\textbf{Compute for selection and deployment.}
Testing programs also consumes forecaster compute. Let
$C_{\mathrm{alloc}}^F$ count the block evaluations used on training
and verification windows, including evaluations of Base. Once
$\hat p_\tau$ has been selected, each subsequent forecast costs
$\kappa(\hat p_\tau)$ block evaluations. If the program serves $N$
forecasts, the forecaster cost per forecast, including its share of allocation, is
\begin{equation}
\bar C^F(N)
=
\kappa(\hat p_\tau)
+
\frac{C_{\mathrm{alloc}}^F}{N}.
\label{eq:amortized}
\end{equation}
The first term is paid on every forecast. The second depends on how
many forecasts reuse the task's chosen program. Reasoner calls and
tokens are counted separately because they have different units from
encoder-block evaluations. We do not assume a particular deployment
length $N$, so the experiments report the cost of finding a program
and the cost of running it separately.

\section{Test-Time Computation as Allocation}
\label{sec:experiments}

Our experiments ask whether test-time computation can be treated as an
allocation problem rather than a fixed property of a frozen forecaster: what the method gains and costs, where it spends compute (\Secref{sec:where}), what shapes deployment (\Secref{sec:feedback})
and what revisits change (\Secref{sec:mechanism}).

\paragraph{Setup.}
\label{sec:setup}
We evaluate 56 tasks from 14 multivariate datasets with 5 to 2{,}000 channels.
Ten use horizons $H\in\{96,192,336,720\}$ with lookback $L=512$, and four shorter ones $H\in\{24,36,48,60\}$ with $L\in\{36,104\}$. Each
series is split chronologically into training, verification and test segments
(Appendix~\ref{app:datasets}). The forecaster is a frozen Chronos-2 with $D=12$ encoder blocks, and the reasoner is GPT-5.6 Sol with one skill for all tasks. Each task runs $R=3$ rounds of at most $m=6$ proposals on up to 16 training windows, with up to 12 verification windows
(Appendices~\ref{app:implementation} and~\ref{app:interaction}). We report the relative change in test MSE and MAE against Base (negative is better), averaged uniformly over tasks, counting tasks that keep Base as zero, and 95\% intervals from a bootstrap over datasets
(Appendix~\ref{app:evaluation}). Deployment cost is $\kappa(\hat p_\tau)/D$, the
block evaluations per forecast relative to Base.

\label{sec:main-results}

\begin{table}[b]
  \vspace{-10pt}
  \caption{Test error and allocation of recursive inference (RI) on Chronos-2,
  averaged over each dataset's four horizons. $\Delta$ is the mean
  horizon-level relative change against Base, not the ratio of the averaged
  errors; gains in \gain{color}. NB: non-Base horizons; Cost: mean $\kappa/D$
  (Base${}=1$).}
  \label{tab:main}
  \centering
  \scriptsize
  \setlength{\tabcolsep}{1.7pt}
  \begin{tabular*}{\textwidth}{@{\extracolsep{\fill}}lrrrrrrcr@{\hspace{4pt}\vrule width 0.4pt\hspace{4pt}}lrrrrrrcr@{}}
    \toprule
    & \multicolumn{3}{c}{MSE $\downarrow$} & \multicolumn{3}{c}{MAE $\downarrow$}
    & \multicolumn{2}{c}{Alloc.}
    & & \multicolumn{3}{c}{MSE $\downarrow$} & \multicolumn{3}{c}{MAE $\downarrow$}
    & \multicolumn{2}{c}{Alloc.} \\
    \cmidrule(lr){2-4}\cmidrule(lr){5-7}\cmidrule(lr){8-9}
    \cmidrule(lr){11-13}\cmidrule(lr){14-16}\cmidrule(l){17-18}
    Dataset & Base & RI & $\Delta$\% & Base & RI & $\Delta$\% & NB & Cost
    & Dataset & Base & RI & $\Delta$\% & Base & RI & $\Delta$\% & NB & Cost \\
    \midrule
    AQShunyi & 0.783 & 0.746 & \gain{$-4.72$} & 0.514 & 0.510 & \gain{$-0.77$} & 4/4 & 1.35 &
      ETTm2 & 0.280 & 0.268 & \gain{$-4.11$} & 0.311 & 0.307 & \gain{$-1.00$} & 4/4 & 1.42 \\
    AQWan & 0.872 & 0.839 & \gain{$-3.79$} & 0.496 & 0.495 & \gain{$-0.29$} & 4/4 & 1.44 &
      NN5 & 0.817 & 0.764 & \gain{$-6.60$} & 0.610 & 0.590 & \gain{$-3.32$} & 4/4 & 1.29 \\
    Covid-19 & 1.382 & 1.382 & $+0.00$ & 0.040 & 0.040 & $+0.03$ & 1/4 & 1.04 &
      NYSE & 0.571 & 0.536 & \gain{$-5.10$} & 0.475 & 0.461 & \gain{$-2.49$} & 4/4 & 1.46 \\
    CzeLan & 0.222 & 0.218 & \gain{$-1.65$} & 0.225 & 0.225 & \gain{$-0.09$} & 3/4 & 1.08 &
      Weather & 0.258 & 0.235 & \gain{$-7.83$} & 0.252 & 0.250 & \gain{$-0.89$} & 4/4 & 1.31 \\
    ETTh1 & 0.418 & 0.410 & \gain{$-1.85$} & 0.412 & 0.413 & $+0.16$ & 3/4 & 1.10 &
      Wike2000 & 496.650 & 470.066 & \gain{$-5.37$} & 1.031 & 1.029 & \gain{$-0.12$} & 4/4 & 1.38 \\
    ETTh2 & 0.352 & 0.349 & \gain{$-0.60$} & 0.377 & 0.376 & \gain{$-0.31$} & 4/4 & 1.31 &
      Wind & 1.253 & 1.206 & \gain{$-3.37$} & 0.765 & 0.755 & \gain{$-1.13$} & 4/4 & 1.38 \\
    ETTm1 & 0.387 & 0.371 & \gain{$-4.04$} & 0.372 & 0.367 & \gain{$-1.34$} & 4/4 & 1.19 &
      ZafNoo & 0.607 & 0.562 & \gain{$-7.31$} & 0.444 & 0.434 & \gain{$-2.22$} & 4/4 & 1.21 \\
    \midrule
    \multicolumn{18}{c}{\textbf{All 56 tasks}:\quad
      MSE \gain{$\mathbf{-4.02}$\%} (48/56 improved)\qquad
      MAE \gain{$\mathbf{-0.98}$\%} (45/56 improved)\qquad
      NB \textbf{51/56}\qquad
      Cost \textbf{1.28}$\times$} \\
    \bottomrule
  \end{tabular*}
\end{table}

\paragraph{Main results.}
Recursive inference lowers error broadly at 1.28 times Base compute. Averaged
over the 56 tasks, it reduces test MSE by 4.02\%
relative to Base (95\% CI 2.83 to 5.22) and test MAE by 0.98\% (95\% CI
0.50 to 1.54; Table~\ref{tab:main}). The gains are broad: MSE decreases on 48
of the 56 tasks and MAE on 45. Leaving out one dataset at a time yields mean MSE reductions between 3.73\% and 4.33\%. Every task runs the same frozen
forecaster, so the gaps across datasets raise a question for
Section~\ref{sec:where}: where, and in what form, do the deployed programs spend extra compute?

\paragraph{Allocation cost.}
\label{sec:robust-cost}
Allocation is a one-time cost that amortizes over deployment.
It costs a median of 5{,}570 block evaluations per task
($C^F_{\mathrm{alloc}}$, \Secref{sec:verification}), the equivalent of 464 Base
forecasts. Spread over the test period, it adds a
median of 0.12 times Base per forecast to the mean deployment cost of 1.28
times Base. Tasks with short test periods carry a larger share. Over three rounds, the reasoner's inputs per task total about $5\times10^{4}$ tokens and its responses
about $4\times10^{3}$ tokens (Appendix~\ref{app:cost}).

\begingroup
\spaceskip=2.5pt plus 1.25pt minus .86pt\relax
\paragraph{Choosing which programs to try.}
\hspace{-.48em}If we keep the set of admissible programs and the verification rule fixed, how much does the choice of search method matter?
In a separate comparison on 60 Chronos-2 tasks, each method has a budget of 18 candidate evaluations per task. Sol reduces test MSE by 4.15\% on average, with improvements on 53 tasks. Monte Carlo tree search, the best of the four conventional searches by mean MSE, reduces it by 1.97\%, with improvements on 33 tasks (Appendix~\ref{app:search-baselines}).\looseness=-1\par\endgroup

\paragraph{Does the procedure carry over to Timestral?}
Timestral-209M \citep{petralia2026timestral} encodes the observed history causally. We let Claude Haiku 5.5 propose which of Timestral's own Transformer blocks to revisit. We evaluate 48 tasks, averaging the four horizons of each dataset. Test MSE falls on all 12 datasets. The mean reduction is 5.97\% overall and 2.19\% if we leave out Covid-19, where the gain is largest (Appendix~\ref{app:timestral}).

\subsection{How is computation allocated across tasks?}
\label{sec:where}

\begin{figure}[t]
  \centering
  \includegraphics[width=0.85\textwidth,trim=0 10pt 0 0,clip]{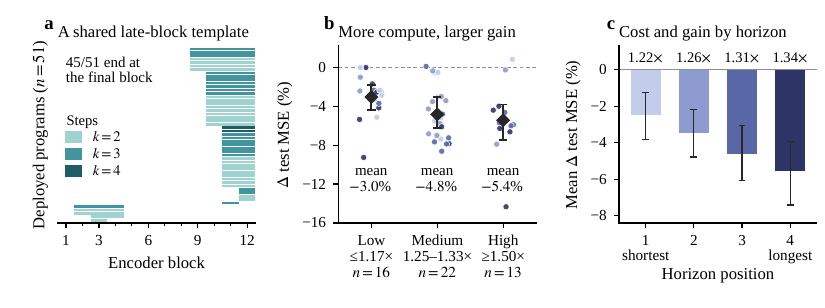}
  \caption{Allocation of deployed compute. (a) Windows of the 51
  deployed programs, shaded by $k$. (b) Test-MSE change by cost level,
  colored by horizon; diamonds: means. (c) Mean change by horizon within datasets (Base as zero); labels: mean cost. Bars:
  95\% bootstrap CIs over datasets.}
  \label{fig:where}
\end{figure}

\paragraph{Structure without a fixed rule.}
The deployed allocations are structured but do not collapse to a single program
(Figure~\ref{fig:where}a). Of the 51 programs selected in place
of Base, 45 end at the final encoder block, consistent with the skill's
late-region prior (\Secref{sec:skill}). Yet five tasks deploy a window within
the first four blocks, among them NYSE at $H=36$ with a 7.9\% reduction in MSE.
Within the shared structure, the 51 tasks use 37 distinct programs, and no
program serves more than six of them. The programs differ in window placement
and width, in the number and size of steps, and in the scope of the
write-back. The skill
thus supplies a reusable structural prior, and recursive reasoning uses
task-specific evidence to instantiate and refine it.

\paragraph{Compute without a fixed multiplier.}
Nor do the allocations collapse to a single compute level.
Deployed costs range from 1.08 to 1.67 times Base, and programs that spend more
tend to reduce MSE more (Spearman $\rho=-0.37$, 95\% CI $-0.65$ to $-0.06$).
The mean reduction rises from 3.0\% for programs costing at most 1.17 times
Base to 5.4\% for those costing at least 1.5 times Base
(Figure~\ref{fig:where}b). A within-dataset comparison across horizon
positions shows the same pattern (Figure~\ref{fig:where}c). From each
dataset's shortest horizon to its longest, the mean cost rises from 1.22 to 1.34
times Base. Over the same range, the mean reduction in MSE more than doubles,
from 2.5\% to 5.6\%. The resulting
allocations thus follow neither a single recipe nor a single compute level:
they vary task by task in both where computation is placed and how much is
spent. \Secref{sec:feedback} asks what measured responses
contribute to the candidates from which these programs are chosen.

\subsection{How do responses and verification shape deployment?}
\label{sec:feedback}

\begin{figure}[t]
  \centering
  \includegraphics[width=0.85\textwidth,trim=0 16pt 0 0,clip]{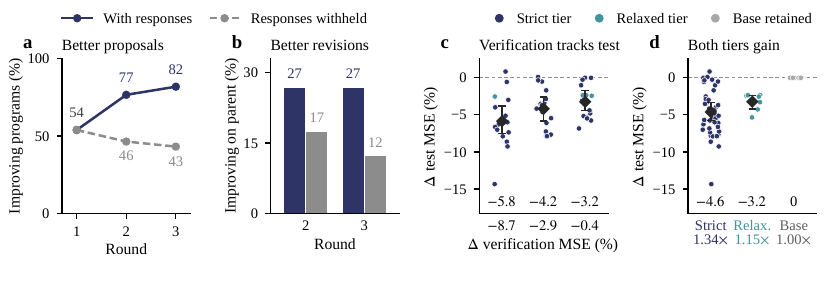}
  \caption{Measured responses improve the candidate pool, and verification
  gains track test gains. (a,\,b) Two runs share round 1; only one then shows measured
  responses. Task-averaged share of proposals lowering both training MSE and MAE
  relative to (a) Base and (b) their parent (named, or the closest earlier).
  (c,\,d) Change in test MSE per task; diamonds: means; bars: 95\% CIs.
  (c) Deployed programs by verification-MSE tercile. (d) All tasks by
  deployment decision.}
  \label{fig:pool-deploy}
\end{figure}

\paragraph{Measured responses improve the next round.}
We compare two runs on all 56 tasks that share the same first round, including
its proposals and their measured responses. From the second round on, one run
shows the reasoner these responses. The other withholds them and lists the
earlier proposals with their rationales but no measured result. Skill, task
evidence, budget and verification are the same, and the runs also differ in
whether the reasoner session continues from the first round
(Appendix~\ref{app:interaction}).
The runs diverge once the responses are shown (Figure~\ref{fig:pool-deploy}a). Over rounds 2 and 3,
the share of programs that lower both training MSE and MAE is 34.3 percentage
points higher with responses (95\% CI 26.1 to 42.9). It is higher on 49 of the
56 tasks and equal on 6.

\paragraph{Measured responses make revisions more effective.}
Beyond tying later proposals more explicitly to earlier programs
(Appendix~\ref{app:interaction}), measured responses improve the quality of
these revisions. With responses, a larger fraction of later proposals lower
both training MSE and MAE relative to the program they revise
(Figure~\ref{fig:pool-deploy}b). The paired difference is 12.0 points (95\% CI 7.2
to 16.3). The pattern remains when the comparison is restricted to proposals
that explicitly name their parent (24\% against 16\%). Measured responses therefore make revisions more likely to improve on their measured parents on the training windows, as recursive reasoning intends (\Secref{sec:loop}).

\paragraph{Verification gains reflect test gains.}
\label{sec:verif-analysis}
Verification outcomes never return to the reasoner (\Secref{sec:verification}). Among deployed programs, larger verification-MSE drops go with larger test-MSE drops (Spearman $\rho=0.39$, 95\% CI 0.04 to 0.67). The third with the largest verification drops reduces test MSE by 5.8\% on average, against 3.2\% for the
third with the smallest drops (Figure~\ref{fig:pool-deploy}c). This evidence
often overrides the training ranking: the program ranked first in training is deployed on only 8 of the 56 tasks, and 5 tasks retain Base. Of the 51
deployed programs, 48 lower test MSE and 45 lower test MAE, and the three that
raise test MSE do so by at most 0.84\%. Strict-tier deployments on 44 tasks reduce test MSE by 4.6\% on average at 1.34
times Base, and the 7 relaxed-tier deployments all lower it, by 3.2\% at 1.15
times Base, although 2 of them raise MAE (Figure~\ref{fig:pool-deploy}d).

\subsection{What revisits can change inside the forecaster?}
\label{sec:mechanism}

\begin{figure}[t]
  \centering
  \includegraphics[width=0.85\textwidth,trim=0 11pt 0 0,clip]{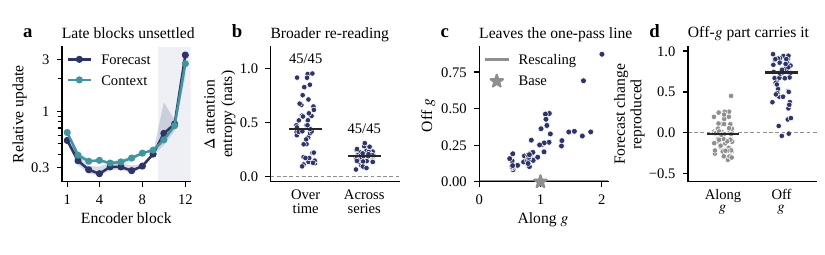}
  \caption{What a revisit changes inside Chronos-2 (training windows). (a) Relative update per block in one pass (median, IQR over tasks); shading: where 45 of 51 deployed windows end. (b) Forecast-token attention-entropy change on the revisit (45 late-window tasks; bars:
  medians). (c) Forecast-token displacement along and off the one-pass update
  $g=F(x)-x$, relative to $\|g\|$; rescaling $g$ stays on the x-axis. (d) Forecast change reproduced by each part alone.}
  \label{fig:mechanism}
\end{figure}

\paragraph{Looping reaches computation that one pass cannot express.}
If a revisit only rescaled the step a window already takes, the
flexibility that recursive inference allocates could be obtained without
computing more. Comparing deployed programs with Base shows it does not (Figure~\ref{fig:mechanism}; Appendix~\ref{app:mechanism}). A single pass
leaves the last blocks the least settled, and this is where most deployed
windows lie (Figure~\ref{fig:mechanism}a). On the revisit, forecast tokens query the history with their updated states and attend more broadly over time
and across series (Figure~\ref{fig:mechanism}b). The forecast state therefore
leaves the line of the one-pass update (Figure~\ref{fig:mechanism}c), and this
off-line component, which no rescaling can produce, carries most of the forecast change (Figure~\ref{fig:mechanism}d). Re-evaluating the frozen blocks
on a revised state reaches a direction that one pass does not: the flexibility that recursive inference allocates. Appendix~\ref{app:forecast-corrections} examines how these changes affect the level, trend and periodic component of the forecast.

\section{Related work}
\label{sec:related_work}

\paragraph{Changing how a frozen model executes.}
Time-series foundation models such as Chronos-2 forecast zero-shot \citep{ansari2025chronos}. Methods serve a task by
fine-tuning or reprogramming pretrained models \citep{zhou2023onefitsall,jin2024timellm},
adapting forecasters during deployment \citep{kim2025battling,im2026cosa}, or changing
their context or surroundings \citep{faw2025incontext,gao2026lightweight}, altering their parameters, inputs or outputs. Models trained to iterate reuse shared blocks
\citep{graves2016adaptive,dehghani2019universal,yang2024looped,geiping2025scaling},
and pretrained language-model layers can be skipped, repeated or looped without
training \citep{sun2025painters,li2026polar,kapl2026growing}. \citet{chen2026trainingfreeloopedtransformers} use damped updates when revisiting frozen layers. Here, a reasoning model uses measured forecast errors to choose which blocks of a separate frozen forecaster to revisit
(Appendix~\ref{app:related}).

\paragraph{Allocating computation from measured responses.}
Language-model test-time computation can be allocated by input difficulty
\citep{snell2025scalingtesttimecompute,damani2025learninghowhardtothink}; for
forecasting, it has been scaled by iterative refinement of language-model forecasters
\citep{le2026efficient} or by specialist portfolios \citep{kayaalp2026testtime}. Language models can also propose candidates from earlier scores
\citep{yang2024opro,liu2024llambo,romeraparedes2024mathematicaldiscoveries}.
Here, candidates are compute programs with rationales. The reasoner reads several measures of forecast error. Later windows held out from proposal generation \citep{cawley2010overfitting} decide
whether any is deployed.

\section{Conclusion}
\label{sec:conclusion}

A single forward pass is only one way of using what a pretrained forecaster has
learned. Recursive inference allocates this execution per task: a reasoning
model proposes and revises compute programs from their measured responses, and later windows decide whether any is deployed. On
Chronos-2, this lowers test MSE by 4.02\% on average at 1.28 times Base
computation, and its revisits reach directions that one pass cannot. Test-time computation can thus be allocated inside a
frozen model, at a cost known in advance, by reasoning about how it computes,
not only what it predicts.

\subsection*{AI use statement}

In this work, we used generative AI tools to assist in implementing methods and
experiments, to provide feedback on experimental design, and to support the
analysis and interpretation of results. We have not used generative AI tools to
propose or refine hypotheses, to develop the conceptual framework, or to clean
or reformat datasets, and generating synthetic data sets, formulating
mathematical claims or proofs, and qualitative or thematic analysis are not
applicable to this work. Additionally, we used generative AI tools to draft and
edit parts of the paper, create figures, write analysis code, and identify and
format references. We have reviewed all AI-assisted work, checking code and
analyses against the experimental outputs and revising all AI-assisted text. We
take responsibility for the final content of this work, including text, claims
or artifacts produced with the aid of generative AI. Separately, a large
language model is a component of the proposed method, and its role is described
in Section~\ref{sec:method}.

\subsection*{Ethics statement}

This work does not involve human subjects. It uses only publicly available
benchmark datasets of aggregate measurements, which contain no personal
information. We therefore see no specific concerns under the ICLR Code of
Ethics beyond those common to forecasting applications in general.

\subsection*{Reproducibility statement}

We have made the following efforts to ensure reproducibility. The method is
fully specified in \Secref{sec:compute-programs} and \Secref{sec:method}, and
the experimental protocol in \Secref{sec:setup}. The appendices describe the
datasets and their splits (Appendix~\ref{app:datasets}), the evaluation and
statistical procedures (Appendix~\ref{app:evaluation}), the implementation and
computing environment (Appendix~\ref{app:implementation}), and the inputs and
outputs of the reasoner (Appendix~\ref{app:interaction}). The source code
will be released upon publication.

\begingroup
\fontencoding{T1}\selectfont
\let\typesetbibitem\bibitem
\RenewDocumentCommand{\bibitem}{o m}{\IfNoValueTF{#1}{\typesetbibitem{#2}}{\typesetbibitem[#1]{#2}}\normalcolor\ignorespaces}

\endgroup

\appendix
\section{Notation}
\label{app:notation}

Table~\ref{tab:notation} collects the symbols used in the main text and in the
appendix, grouped by the part of the method they belong to.

\begin{table}[h]
  \caption{Notation.}
  \label{tab:notation}
  \centering
  \small
  \renewcommand{\arraystretch}{1.08}
  \begin{tabular}{@{}L{0.24\textwidth}L{0.7\textwidth}@{}}
    \toprule
    Symbol & Meaning \\
    \midrule
    \multicolumn{2}{@{}l}{\textit{Data and forecaster}} \\
    $\tau$ & A task: one dataset at one horizon \\
    $C$, $L$, $H$ & Number of channels, lookback (context length), horizon \\
    $t$, $\mathbf X_t$, $\mathbf Y_t$ & Forecast origin, its context in
    $\mathbb R^{C\times L}$ and its target in $\mathbb R^{C\times H}$ \\
    $\sigma$, $\mathcal O_\sigma$ & Segment (training, verification or test) and
    the origins whose target lies in it \\
    $\widehat{\mathcal R}_\sigma(f)$ & Mean squared error of $f$ over
    $\mathcal O_\sigma$ \\
    $f_\theta$; $\mathrm{tok}_H$, $\mathrm{head}$ & Frozen forecaster with parameters $\theta$; its token preparation and prediction head \\
    $D$; $B_1,\ldots,B_D$ & Number of encoder blocks; the encoder blocks \\
    \midrule
    \multicolumn{2}{@{}l}{\textit{Programs and cost}} \\
    $p$, $\mathcal P$; $p_0$ & Compute program and the program space; Base, the
    standard execution \\
    $\Phi_p$, $f_\theta^{p}$ & Execution defined by $p$ and the resulting
    forecaster \\
    $[a,b]$, $w$; $F$ & Window of blocks $B_a,\ldots,B_b$ and its width
    $w=b-a+1$; the window map $B_b\circ\cdots\circ B_a$ \\
    $k$, $\alpha$, $s$ & Number of steps, step size, and window evaluations per
    step \\
    $\mathbf u$; $S$ & Token mask that selects the states a program rewrites;
    blocks skipped outside the window \\
    $\kappa(p)$; $\kappa_{\max}$ & Block evaluations per forecast of $p$
    ($\kappa(p_0)=D$); the execution budget \\
    \midrule
    \multicolumn{2}{@{}l}{\textit{Recursive inference}} \\
    $\mathcal K$ & The skill: model-specific knowledge given to the reasoner \\
    $e_\tau$ & Task evidence computed on the training segment \\
    $R$, $m$; $M=Rm$ & Number of rounds and proposals per round; the proposal
    budget \\
    $\mathcal P_{r,d}$; $\mathcal H_{r-1,d}$ & Programs proposed in round $r$ for dataset $d$; the
    history of earlier programs, rationales and responses \\
    $h_p$; $\rho_p$ & Rationale of $p$ (hypothesis, evidence, failure
    condition); its training response (effect, agreement, support,
    concentration) \\
    $\hat p_\tau$ & Program deployed on task $\tau$ after verification \\
    \midrule
    \multicolumn{2}{@{}l}{\textit{Evaluation and cost accounting}} \\
    $\delta_\tau$ & Relative change in test error of $\hat p_\tau$ with respect to
    Base \\
    $G$ & Number of datasets, over which confidence intervals are bootstrapped \\
    $C^{F}_{\mathrm{alloc}}$; $N$ & Block evaluations spent on allocation for a
    task; the number of forecasts that reuse $\hat p_\tau$ \\
    \bottomrule
  \end{tabular}
\end{table}

\section{Extended related work}
\label{app:related}

\paragraph{Time-series foundation models.}
Besides Chronos and Chronos-2, pretrained forecasters include TimesFM, Moirai,
MOMENT, Timer, Time-MoE and Sundial
\citep{das2024decoder,woo2024unified,goswami2024moment,liu2024timer,shi2025timemoe,liu2025sundial}.
Most of them forecast zero-shot across domains, and the adaptation methods of
\Secref{sec:related_work} change their parameters, inputs or outputs.

\paragraph{Allocating and iterating depth.}
Residual blocks can be read as iterative refinement of a shared representation
\citep{greff2017highway,jastrzebski2018residual}.
Depth can also be allocated per input or per token by learned mechanisms, such
as confidence-based early exits during decoding \citep{schuster2022confident}
or routers that give each token its own recursion depth
\citep{bae2025mixture}. Iterating a block raises the question of where the
iteration settles and how far it can go. Deep equilibrium models solve directly
for the fixed point of a repeated layer \citep{bai2019deep}, whereas recurrent
networks run for too many iterations can degrade their state unless the
architecture recalls its input \citep{bansal2022end}. In recursive inference,
the damped update limits each step, and verification keeps Base whenever a
revisit does not hold on later windows. Pretrained language models also keep
much of their accuracy when adjacent layers are deleted or swapped
\citep{lad2025remarkable}, and time-series foundation models show redundancy
across layers \citep{wilinski2025exploring}, which suggests that the blocks of
a trained model are not tied to a single order or number of passes.

\paragraph{Revising from feedback.}
Language models can refine their outputs from self-generated feedback
\citep{madaan2023selfrefine} or from verbal reflections on task feedback
\citep{shinn2023reflexion}. In these settings, the model's output is the
artifact that is improved. In recursive inference, the reasoner's output is a
hypothesis about computation, and the frozen forecaster's measured response
decides whether it holds.

\paragraph{Choosing configurations under small budgets.}
Configurations are also chosen under small evaluation budgets by Bayesian
optimization \citep{snoek2012practicalbayesianoptimization} and by automated
model selection, including for forecasting \citep{fischer2024autoxpcr}.

\section{Datasets and protocol}
\label{app:datasets}

Table~\ref{tab:datasets} lists the 14 multivariate datasets. We use them as distributed with TSFM-Bench~\citep{li2025tsfmbench}. Following the
source attributions of TSFM-Bench and TFB~\citep{qiu2024tfb}, the datasets derive
from ETT
\citep{zhou2021informer}, Weather \citep{wu2021autoformer}, Wind
\citep{li2022generative}, the Beijing multi-site air-quality data for AQShunyi
and AQWan \citep{zhang2017cautionary}, the SAPFLUXNET database for CzeLan and
ZafNoo \citep{poyatos2021sapfluxnet}, Covid-19
\citep{panagopoulos2021transfer}, NYSE \citep{feng2019temporal}, NN5
\citep{bentaieb2012review} and Wike2000 \citep{gasthaus2019probabilistic}. Each
dataset is split chronologically into training, verification and test
segments. The split is
70/10/20 in general and 60/20/20 for the ETT and air-quality series. Every channel is
standardized with the mean and standard deviation of its training segment, and
all errors are computed on this scale. A forecast origin $t$ uses the $L$
preceding steps as context and predicts the next $H$ steps. An origin belongs
to a segment when its whole target interval lies in that segment. Test
evaluation uses every rolling origin of the test segment with stride one, so
the number of test origins ranges from 100 to 11{,}425 per task.

\begin{table}[h]
  \caption{Datasets. Split: training/verification/test percentages. Test
  origins: range over the four horizons.}
  \label{tab:datasets}
  \centering
  \small
  \setlength{\tabcolsep}{4pt}
  \begin{tabular}{@{}llrrrlcr@{}}
    \toprule
    Dataset & Freq. & Channels & Length & $L$ & Horizons $H$ & Split & Test origins \\
    \midrule
AQShunyi & 1h & 11 & 35{,}064 & 512 & 96, 192, 336, 720 & 60/20/20 & 6{,}294--6{,}918 \\
AQWan & 1h & 11 & 35{,}064 & 512 & 96, 192, 336, 720 & 60/20/20 & 6{,}294--6{,}918 \\
Covid-19 & 1d & 948 & 1{,}392 & 36 & 24, 36, 48, 60 & 70/10/20 & 220--256 \\
CzeLan & 30min & 11 & 19{,}934 & 512 & 96, 192, 336, 720 & 70/10/20 & 3{,}268--3{,}892 \\
ETTh1 & 1h & 7 & 14{,}400 & 512 & 96, 192, 336, 720 & 60/20/20 & 2{,}161--2{,}785 \\
ETTh2 & 1h & 7 & 14{,}400 & 512 & 96, 192, 336, 720 & 60/20/20 & 2{,}161--2{,}785 \\
ETTm1 & 15min & 7 & 57{,}600 & 512 & 96, 192, 336, 720 & 60/20/20 & 10{,}801--11{,}425 \\
ETTm2 & 15min & 7 & 57{,}600 & 512 & 96, 192, 336, 720 & 60/20/20 & 10{,}801--11{,}425 \\
NN5 & 1d & 111 & 791 & 104 & 24, 36, 48, 60 & 70/10/20 & 100--136 \\
NYSE & 1d & 5 & 1{,}243 & 36 & 24, 36, 48, 60 & 70/10/20 & 190--226 \\
Weather & 10min & 21 & 52{,}696 & 512 & 96, 192, 336, 720 & 70/10/20 & 9{,}821--10{,}445 \\
Wike2000 & 1d & 2{,}000 & 792 & 36 & 24, 36, 48, 60 & 70/10/20 & 100--136 \\
Wind & 15min & 7 & 48{,}673 & 512 & 96, 192, 336, 720 & 70/10/20 & 9{,}016--9{,}640 \\
ZafNoo & 30min & 11 & 19{,}225 & 512 & 96, 192, 336, 720 & 70/10/20 & 3{,}126--3{,}750 \\
    \bottomrule
  \end{tabular}
\end{table}

\section{Evaluation details}
\label{app:evaluation}

\paragraph{Error measures.}
For a segment $\sigma\in\{\mathrm{tr},\mathrm{va},\mathrm{te}\}$, let
$\mathcal O_\sigma$ be the forecast origins whose target interval lies in
$\sigma$ (Appendix~\ref{app:datasets}). The error of a forecaster $f$ on the
segment is
\[
  \widehat{\mathcal R}_\sigma(f)=\frac{1}{|\mathcal O_\sigma|}
  \sum_{t\in\mathcal O_\sigma}\frac{1}{CH}
  \bigl\lVert f(\mathbf X_t)-\mathbf Y_t\bigr\rVert_F^2 ,
\]
the mean squared error over origins, channels and forecast steps; MAE is
defined in the same way with absolute errors.

\paragraph{Aggregate change.}
For a task $\tau$, let
\[
  \delta_\tau=\frac{\widehat{\mathcal R}_{\mathrm{te}}\bigl(f_\theta^{\hat p_\tau}\bigr)}
  {\widehat{\mathcal R}_{\mathrm{te}}\bigl(f_\theta^{p_0}\bigr)}-1
\]
be the relative change in test error of the deployed program with respect to
Base, computed from unrounded errors; MAE is treated in the same way. A task
that retains Base has $\hat p_\tau=p_0$ and hence $\delta_\tau=0$. The reported
change is the uniform mean of $\delta_\tau$ over the 56 tasks. Each of the
$G=14$ datasets contributes its four horizons, so this mean equals the mean of
the dataset-level averages
$\bar\delta_d=\frac14\sum_{\tau\in\mathcal T_d}\delta_\tau$, where
$\mathcal T_d$ is the set of tasks of dataset $d$.

\paragraph{Confidence intervals.}
The four horizons of a dataset share the same series and test period, so their
changes are not independent, and we therefore resample datasets rather than
tasks. Each of $10{,}000$ bootstrap replicates draws $G$ datasets with
replacement and averages their $\bar\delta_d$, and the 95\% interval spans the
2.5th to the 97.5th percentile of the replicates. The same scheme gives every
interval reported in \Secref{sec:experiments}. Table~\ref{tab:ci} shows that the interval is
insensitive to its construction. A bias-corrected and accelerated (BCa)
bootstrap and a Student's $t$ interval on the 14 dataset-level averages yield
nearly the same bounds, and none of them includes zero. The intervals describe
variation across datasets, with the forecast windows of each task and the
proposals of the reasoner held fixed. Two further checks show that the mean is
not carried by a few tasks. The median task changes MSE by $-4.07\%$, and
leaving out one dataset at a time gives means between $-4.33\%$ and
$-3.73\%$.

\begin{table}[h]
  \caption{Robustness of the confidence interval. Mean relative change in test
  error over the 56 tasks and its 95\% confidence interval under three
  constructions. Both bootstraps resample the 14
  datasets with 10{,}000 replicates; the Student's $t$ interval uses the 14
  dataset-level means. $^\dagger$Interval reported in the main text.}
  \label{tab:ci}
  \centering
  \small
  \renewcommand{\arraystretch}{1.1}
  \begin{tabular}{@{}lcc@{}}
    \toprule
    & $\Delta$MSE (\%) & $\Delta$MAE (\%) \\
    \midrule
    Mean over 56 tasks & $-4.02$ & $-0.98$ \\
    \addlinespace[2pt]
    \multicolumn{3}{@{}l}{\textit{95\% confidence interval}} \\
    \quad Percentile bootstrap$^\dagger$ & $-5.22$ to $-2.83$ & $-1.54$ to $-0.50$ \\
    \quad Bias-corrected and accelerated bootstrap & $-5.20$ to $-2.80$ & $-1.64$ to $-0.54$ \\
    \quad Student's $t$, 13 degrees of freedom & $-5.40$ to $-2.64$ & $-1.59$ to $-0.38$ \\
    \bottomrule
  \end{tabular}
\end{table}

\section{Implementation details}
\label{app:implementation}

\paragraph{Forecaster and environment.}
We use Chronos-2 (\texttt{amazon/chronos-2}, revision \texttt{29ec3766}, 119.5M
parameters) in float32 with its median forecast and seed 2025, and its
parameters are never updated. Each task runs the native multivariate model with
cross-learning across series disabled and a context length equal to the lookback
$L$. The model also rescales each input window internally before prediction;
this step is part of its standard execution and is separate from the
training-segment standardization of Appendix~\ref{app:datasets}. The encoder has
$D=12$ blocks, which the paper indexes $B_1,\ldots,B_D$ from the input side. All
forecaster evaluations of the main run, from training responses to the test
period, ran on NVIDIA A800-SXM4-80GB GPUs with Python 3.11.16 and PyTorch 2.8.0
(CUDA 12.8).

\paragraph{Program space.}
A program specifies a window $[a,b]$ of contiguous encoder blocks, a solver, a
number of steps $1\le k\le 8$, a step size $\alpha\in(0,1]$, and a mask and
reference. It may also replace a set $S$ of blocks outside the window by the
identity. The solvers are the damped update of
Equation~\ref{eq:damped} ($s=1$ window evaluation per step) and multi-stage
updates with $s=2$ (Heun, midpoint, Ralston), $s=3$ (RK3) and $s=4$ (RK4). Three
mask--reference pairs are admissible: all states with input reference, forecast
tokens with input reference, and forecast tokens with canonical reference. For
Chronos-2, the forecast tokens are the $\lceil H/16\rceil$ output patch tokens. The admissible space contains the programs with
$\kappa(p)\le\kappa_{\max}=4D=48$ block evaluations. All 1{,}000 programs
proposed in the main run use the damped update, with $2\le k\le5$,
$0.1\le\alpha\le1$, no skipped blocks and $\kappa(p)\le22$.

\paragraph{Masked update.}
Let $x$ be the state entering the window, $c=F(x)$ the output of the window's
standard execution, $\mathbf u$ the mask and $\bar{\mathbf u}=\mathbf 1-\mathbf u$.
The first step reuses $c$ for every mask and reference, so it adds no
computation:
\[
  z^{(1)}=x+\alpha\,\mathbf u\odot(c-x).
\]
Each later step evaluates the window once, on the full token sequence, at a
probe state whose masked tokens take their current values and whose unmasked
tokens are set to a reference $r$:
\[
  z^{(j+1)}=z^{(j)}+\alpha\,\mathbf u\odot\bigl(F(\mathbf u\odot z^{(j)}
  +\bar{\mathbf u}\odot r)-z^{(j)}\bigr),\qquad j=1,\ldots,k-1,
\]
with $r=x$ for the input reference and $r=c$ for the canonical reference.
Unmasked tokens are not written during the update and are returned to their
canonical values afterwards, so the window outputs
$\mathbf u\odot z^{(k)}+\bar{\mathbf u}\odot c$. The update therefore performs
$k-1$ additional window evaluations, as counted by Equation~\ref{eq:program-cost}. With
the all-state mask ($\mathbf u=\mathbf 1$) it reduces to
Equation~\ref{eq:damped}. With $k=1$, the choice of reference has no effect on the output.
Multi-stage solvers follow the same rule: only their first window evaluation
reuses $c$.

\paragraph{Verification.}
Verification uses up to 12 non-overlapping windows of the verification segment.
For the 16 tasks whose verification segment admits fewer than four such
windows, it uses four evenly spaced overlapping windows instead. Candidates are
verified in batches of four in the order of their training MSE, and
verification stops after the first batch that contains an admitted candidate.
The strict tier admits a candidate that meets five conditions. Its verification
MSE ratio is below 1, and its MAE ratio is at most 1.01. It lowers MSE on at
least 60\% of the windows, and its worst per-window MSE ratio is at most 1.10.
Finally, it is evaluated on at least four windows. When no candidate is admitted, the relaxed
tier keeps the MSE, MAE and window-count conditions and drops the other two.
Within the first batch that contains an admitted candidate, the one with the
lowest verification MSE is deployed, with ties broken by MAE and then by the
program key.

\section{Reasoner}
\label{app:interaction}

\paragraph{Model, inputs and outputs.}
The reasoner is GPT-5.6 Sol with its reasoning effort set to low.
Table~\ref{tab:reasoner-io} lists what it receives in each round and what it
returns, following the allocation step of Equation~\ref{eq:allocation}. The skill $\mathcal K$ and the task evidence
$e_\tau$, computed on the training segment, are given in every round. From the
second round on, the history $\mathcal H_{r-1,d}$ adds every earlier program
together with the rationale it was proposed with and the training response it
produced. The reasoner returns the next programs $\mathcal P_{r,d}$, each with its
own rationale. It also returns a decision summary that states what the
responses so far have established and what the new round tests.

\begin{table}[h]
  \caption{What the reasoner receives and returns. Statistics are named here and
  defined in Tables~\ref{tab:evidence-stats} and~\ref{tab:response-stats}.}
  \label{tab:reasoner-io}
  \centering
  \small
  \renewcommand{\arraystretch}{1.12}
  \begin{tabular}{@{}L{0.2\textwidth}L{0.76\textwidth}@{}}
    \toprule
    \multicolumn{2}{@{}l}{\textit{Given in every round}} \\
    \midrule
    Knowledge $\mathcal K$ & The skill (Appendix~\ref{app:skill}); the
    output schema; the budget (three rounds of at most six programs); the
    supported solvers \\
    Task description & Task name; channels; context length; horizon;
    horizon-to-context ratio; length of the training segment \\
    Task evidence $e_\tau$ & \emph{Segment summary}: lag-1 autocorrelation;
    recent shift in mean and ratio of standard deviations; spectral peak
    fraction; spread of channel scales.\newline
    \emph{Context statistics} (mean and standard deviation over eight training
    contexts): median and 90th-percentile cross-channel correlation; trend
    correlation; lag-1 autocorrelation; leading shared-energy fraction;
    normalized effective rank; recent shifts in mean and log volatility \\
    Window design & Origins of the up to 16 training and up to 12 verification
    windows \\
    \midrule
    \multicolumn{2}{@{}l}{\textit{Added from round 2: the history $\mathcal H_{r-1,d}$, for every earlier program}} \\
    \midrule
    Rationale $h_p$ & Parameters; hypothesis; evidence; failure condition \\
    Response $\rho_p$ & \emph{Effect}: MSE and MAE ratios to Base.
    \emph{Agreement}: per-window MSE and MAE ratios. \emph{Support}: fraction of
    windows improved; worst-window ratio; ratios over the earlier and later half
    of the windows; share of Base error on improved windows.
    \emph{Concentration}: per-window gain contributions; total gain and harm;
    largest-gain window and the ratio without it; leave-one-window-out ratios \\
    Round summaries & The decision summary of every earlier round \\
    Pool diagnostics & Numbers of programs that lower MSE, lower MSE and MAE, and
    meet the admission limits on the training windows; correlation of per-window
    responses for every pair of programs \\
    \midrule
    \multicolumn{2}{@{}l}{\textit{Returned in each round: the new programs $\mathcal P_{r,d}$}} \\
    \midrule
    Programs & Up to six, each with its parameters and rationale $h_p$ \\
    Decision summary & What the responses so far establish, what remains open,
    and what the new round tests \\
    \bottomrule
  \end{tabular}
\end{table}

\paragraph{Task evidence and training responses.}
Table~\ref{tab:evidence-stats} defines the statistics of the task evidence
$e_\tau$, grouped by the dependence, non-stationarity and cross-channel structure they describe (\Secref{sec:skill}). All of them are computed on the
standardized training segment. The context statistics use eight context
windows whose endpoints are evenly spaced over the segment, and each is reported
as its mean and standard deviation over the eight windows. Each proposed program
is evaluated on up to 16 non-overlapping training windows at evenly spaced origins (fewer for the ten tasks with a short training segment),
paired with Base on the same windows, and Table~\ref{tab:response-stats}
defines its response $\rho_p$. Base is evaluated once per task and phase and
reused. The first round includes at least one alternative outside the region
that the skill favors.

\begin{table}[h]
  \caption{Statistics of the task evidence $e_\tau$. They are grouped by the
  aspect of the task they describe. S: segment summary; C: context statistics, reported
  as mean and standard deviation over eight contexts. Channel-wise quantities
  are summarized by their median over channels.}
  \label{tab:evidence-stats}
  \centering
  \small
  \renewcommand{\arraystretch}{1.1}
  \begin{tabular}{@{}L{0.25\textwidth}L{0.41\textwidth}L{0.28\textwidth}@{}}
    \toprule
    Statistic & Definition & What it indicates \\
    \midrule
    \multicolumn{3}{@{}l}{\textit{Temporal dependence}} \\
    Lag-1 autocorrelation (S, C) & Lag-one normalized inner product of each
    channel & How persistent each series is from step to step \\
    Trend correlation (C) & Absolute correlation of each channel with a linear
    time trend & How strongly the context trends \\
    Spectral peak fraction (S) & Share of spectral energy in the dominant
    frequency of the last context-length block & Whether one periodicity
    dominates \\
    \midrule
    \multicolumn{3}{@{}l}{\textit{Non-stationarity near the forecast origin}} \\
    Recent mean shift (S, C) & Absolute shift in mean between the last two
    context-length blocks (S) or quarters of the context (C) & Drift in level \\
    Recent volatility change (S, C) & Ratio (S) or absolute log ratio (C) of
    standard deviations between the same two parts & Change in variability \\
    \midrule
    \multicolumn{3}{@{}l}{\textit{Cross-channel structure}} \\
    Cross-channel correlation (C) & Median and 90th percentile of the absolute
    pairwise correlation between channels (at most 256 channels) & How strongly
    channels move together \\
    Leading shared-energy fraction (C) & Largest squared singular value over the
    sum of all squared singular values & Dominance of one common component \\
    Normalized effective rank (C) & Exponential of the entropy of the squared
    singular values, over the smaller of the number of channels and the context
    length & Number of distinct components, relative to its maximum \\
    Spread of channel scales (S) & Ratio of the 95th to the 5th percentile of
    the channel standard deviations & How unequal the channel magnitudes are \\
    \bottomrule
  \end{tabular}
\end{table}

\begin{table}[h]
  \caption{Statistics of the training response $\rho_p$. They are computed over
  the program's training windows, relative to Base on the same windows. Each group
  answers one question about the program's effect.}
  \label{tab:response-stats}
  \centering
  \small
  \renewcommand{\arraystretch}{1.1}
  \begin{tabular}{@{}L{0.15\textwidth}L{0.5\textwidth}L{0.29\textwidth}@{}}
    \toprule
    Group & Statistics & Question it answers \\
    \midrule
    Effect & MSE and MAE ratios to Base, pooled over the windows & Does the
    program lower error overall? \\
    Agreement & MSE and MAE ratios on each window & Do the two errors move
    together, window by window? \\
    Support & Fraction of windows with a lower MSE; worst per-window MSE ratio;
    pooled MSE ratios over the earlier and the later half of the windows; share
    of Base error on the windows with a lower MSE & Does the gain hold across
    windows and over time? \\
    Concentration & Contribution of each window to the MSE gain; total positive
    gain and total harm; the window with the largest gain and the MSE ratio
    without it; leave-one-window-out MSE ratios & Is the gain carried by a few
    windows? \\
    \bottomrule
  \end{tabular}
\end{table}

\raggedbottom
\paragraph{An example exchange.}
The exchange below shows recursive inference at work on one task, Wind at
$H=720$, condensed from the recorded rounds. The reasoner's text is shortened,
only the responses it acts on are shown, and all numbers are training ratios to
Base unless stated otherwise.

\newtcolorbox{reasonerbox}[1]{breakable, colback=blue!3, colframe=blue!45!black,
  boxrule=0.4pt, arc=1.5pt, left=4pt, right=4pt, top=2pt, bottom=2pt,
  fonttitle=\footnotesize\bfseries, title={#1}, colbacktitle=blue!10,
  coltitle=black, before skip=5pt, after skip=3pt}
\newtcolorbox{responsebox}[1]{breakable, colback=white, colframe=black!40,
  boxrule=0.4pt, arc=1.5pt, left=4pt, right=4pt, top=2pt, bottom=2pt,
  fonttitle=\footnotesize\bfseries, title={#1}, colbacktitle=black!8,
  coltitle=black, before skip=3pt, after skip=5pt}
\newenvironment{turn}{\footnotesize\begin{tabular}{@{}p{0.11\linewidth}p{0.845\linewidth}@{}}}{\end{tabular}}
\newenvironment{resp}{\footnotesize\centering\setlength{\tabcolsep}{6pt}\begin{tabular}{@{}lccc@{}}\toprule Program & MSE & MAE & Window 12 \\ \midrule}{\bottomrule\end{tabular}\par}
\newcommand{\hl}[1]{\textbf{#1}}

\noindent\footnotesize Unless noted, programs use the damped update with $k=2$ on
the forecast tokens with the canonical reference; ratios are to Base on the 16
training windows, and Window 12 is the MSE ratio on the window where losses
concentrate.\normalsize

\begin{reasonerbox}{Round 1 \textperiodcentered\ Reasoner}
\begin{turn}
\textsf{Reads} & The skill: test the last encoder blocks first. The task
evidence: a horizon-to-context ratio of 1.41 and a clear shift in recent
volatility, which motivate measurement but do not decide the width, the number
of steps or a safe step size. \\
\textsf{Designs} & Six matched contrasts: width ($B_{12}$ against
$B_{10\text{--}12}$), step size on the wide window (0.25, 0.5, 0.75), scope and
reference, and an early window as a control for placement. \\
\textsf{States} & For each program an expectation and a refutation condition;
for \hl{P1} (step 0.75), a stronger correction at the same cost, refuted if it
loses to step 0.25 on MSE without a compensating gain.
\end{turn}
\end{reasonerbox}

\begin{responsebox}{Round 1 \textperiodcentered\ Measured responses}
\begin{resp}
$B_{12}$, $\alpha=0.5$ & 0.986 & 0.995 & 1.008 \\
$B_{10\text{--}12}$, $\alpha=0.25$ & 0.967 & 0.989 & 1.039 \\
$B_{10\text{--}12}$, $\alpha=0.5$ & 0.938 & 0.976 & 1.039 \\
\hl{P1}: $B_{10\text{--}12}$, $\alpha=0.75$ & \hl{0.926} & 0.972 & 1.047 \\
$B_{10\text{--}12}$, $\alpha=0.5$, all states, input ref. & 0.947 & 0.979 & 1.029 \\
$B_{2\text{--}4}$, $\alpha=0.5$ & 0.991 & 0.996 & 0.996 \\
\end{resp}
\smallskip{\footnotesize P1 lowers MSE on 15 of 16 windows and keeps a ratio
of 0.929 without its largest-gain window.}
\end{responsebox}

\begin{reasonerbox}{Round 2 \textperiodcentered\ Reasoner}
\begin{turn}
\textsf{Finds} & A wider window and a larger step lower the mean error, and the
gain is broad; the loss concentrates in window 12 and grows with the step. \\
\textsf{Asks} & How far do strength and width help, and can the loss in window
12 be avoided? \\
\textsf{Tests} & From P1: steps 0.9 and 1.0 (\hl{P2a}); the window one block
wider (\hl{P2b}) and one narrower; other scopes and references. \\
\textsf{Caveat} & Stronger steps may amplify the loss in window 12.
\end{turn}
\end{reasonerbox}

\begin{responsebox}{Round 2 \textperiodcentered\ Measured responses (window $B_{10\text{--}12}$ unless noted)}
\begin{resp}
$\alpha=0.9$ & 0.922 & 0.970 & 1.050 \\
\hl{P2a}: $\alpha=1.0$ & \hl{0.920} & 0.970 & 1.051 \\
\hl{P2b}: $B_{9\text{--}12}$, $\alpha=0.75$ & \hl{0.920} & 0.970 & 1.052 \\
$B_{11\text{--}12}$, $\alpha=0.75$ & 0.939 & 0.975 & 1.016 \\
$\alpha=0.75$, all states, input ref. & 0.928 & 0.972 & 1.044 \\
$\alpha=0.75$, input ref. & 0.957 & 0.983 & 1.006 \\
\end{resp}
\end{responsebox}

\begin{reasonerbox}{Round 3 \textperiodcentered\ Reasoner}
\begin{turn}
\textsf{Finds} & Along step size and width the mean gain levels off: P2a and
P2b reach 0.920 and neither dominates the other, while avoiding the loss in
window 12 costs mean error. The number of steps has not
been measured at this horizon. \\
\textsf{Tests} & Combinations of the measured boundaries and strengths, one
block of further placement, and a bounded question about the number of steps: \hl{P3}, P1 with a
third step, which changes only $k$ and stays within 18 block evaluations. \\
\textsf{States} & P3 is expected to extend P1's mean benefit and is refuted if
its MSE does not improve on P1, or if MAE, support and the worst window all
deteriorate. \\
\textsf{Caveat} & A third step may sharply worsen the loss in window 12.
\end{turn}
\end{reasonerbox}

\begin{responsebox}{Round 3 \textperiodcentered\ Measured responses (window $B_{10\text{--}12}$ unless noted)}
\begin{resp}
$B_{9\text{--}12}$, $\alpha=1.0$ & 0.913 & 0.968 & 1.062 \\
$B_{11\text{--}12}$, $\alpha=1.0$ & 0.932 & 0.973 & 1.014 \\
$B_{8\text{--}12}$, $\alpha=0.75$ & 0.912 & 0.967 & 1.054 \\
$k=3$, $\alpha=0.5$ & 0.896 & 0.962 & 1.090 \\
\hl{P3}: $k=3$, $\alpha=0.75$ & \hl{0.887} & 0.960 & 1.104 \\
$\alpha=1.0$, all states, input ref. & 0.920 & 0.970 & 1.051 \\
\end{resp}
\smallskip{\footnotesize P3 is not refuted: its MSE improves on P1 and its MAE
and support do not deteriorate, while window 12 worsens as the caveat
anticipated.}
\end{responsebox}

\begin{responsebox}{Verification and test}
\footnotesize Verification admits P3 with the lowest verification MSE in its
batch (MSE ratio 0.927, MAE ratio 0.974), and it is deployed. On the test
period it reduces MSE by 6.6\% and MAE by 2.1\% relative to Base.
\end{responsebox}

Read against the method, the exchange shows each element of recursive
inference. The first round uses the skill and the task evidence to design
matched contrasts rather than to pick a program. Every proposal states what it
expects and when it counts as refuted (\Secref{sec:loop}). The reasoner reads
each response along several aspects at once: the effect on MSE and MAE, its
support across windows, and where its losses are concentrated. This reading
lets it see, in round 3, that the controls it had explored were saturating, so
it turns to one it had not measured. That change yields the largest gain of the
trajectory, and the stated caveat anticipates the cost that comes with it.
Each revision changes one control of a program named in the history, so that
its response can be attributed to that change. Verification then decides
deployment on later windows, and the program it admits is the one the reasoner
constructed from the measured responses.

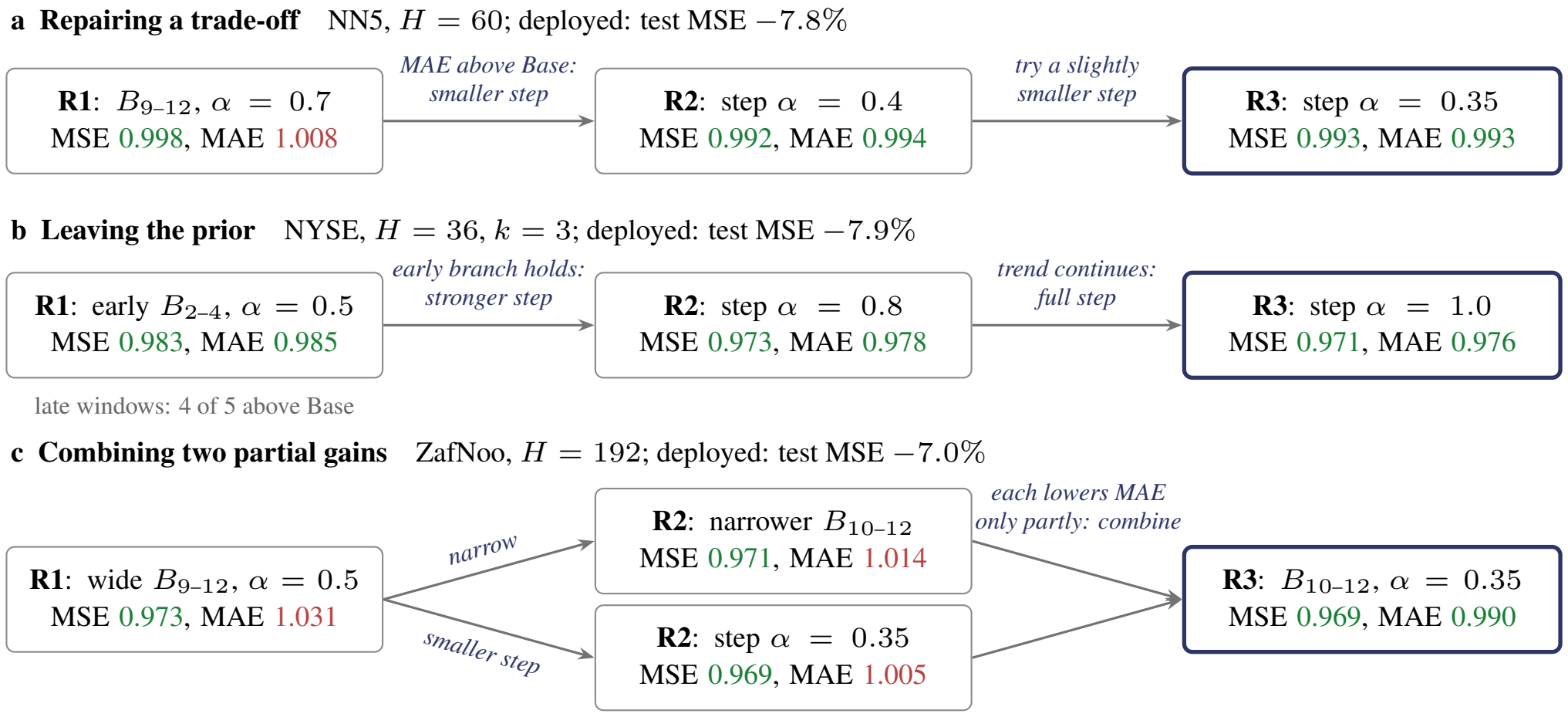
\begin{figure}[h!]
  \centering
  \definecolor{upc}{HTML}{1A7F37}\definecolor{dnc}{HTML}{B64342}
  \definecolor{rsn}{HTML}{2E3466}
  \newcommand{\good}[1]{\textcolor{upc}{#1}}
  \newcommand{\bad}[1]{\textcolor{dnc}{#1}}
  \begin{tikzpicture}[
      font=\scriptsize,
      box/.style={draw=black!45, rounded corners=2pt, align=center,
        text width=3.05cm, inner sep=2.5pt, fill=white, minimum height=0.9cm},
      dep/.style={box, draw=rsn, line width=1pt},
      arr/.style={-{Stealth[length=1.4mm]}, black!55, semithick},
      why/.style={font=\tiny\itshape, text=rsn, align=center},
      head/.style={anchor=west, font=\scriptsize}]
    \node[head] at (0,0.85) {\textbf{a}\enspace\textbf{Repairing a trade-off}\quad
      NN5, $H=60$; deployed: test MSE $-7.8\%$};
    \node[box] (a1) at (1.7,0) {\textbf{R1}: $B_{9\text{--}12}$, $\alpha=0.7$\\[1pt]
      MSE \good{0.998}, MAE \bad{1.008}};
    \node[box] (a2) at (6.75,0) {\textbf{R2}: step $\alpha=0.4$\\[1pt]
      MSE \good{0.992}, MAE \good{0.994}};
    \node[dep] (a3) at (11.8,0) {\textbf{R3}: step $\alpha=0.35$\\[1pt]
      MSE \good{0.993}, MAE \good{0.993}};
    \draw[arr] (a1) -- node[why, above] {MAE above Base:\\smaller step} (a2);
    \draw[arr] (a2) -- node[why, above] {try a slightly\\smaller step} (a3);
    \node[head] at (0,-0.95) {\textbf{b}\enspace\textbf{Leaving the prior}\quad
      NYSE, $H=36$, $k=3$; deployed: test MSE $-7.9\%$};
    \node[box] (b1) at (1.7,-1.75) {\textbf{R1}: early $B_{2\text{--}4}$, $\alpha=0.5$\\[1pt]
      MSE \good{0.983}, MAE \good{0.985}};
    \node[font=\tiny, text=black!60, anchor=north] at ([yshift=-1pt]b1.south) {late windows: 4 of 5 above Base};
    \node[box] (b2) at (6.75,-1.75) {\textbf{R2}: step $\alpha=0.8$\\[1pt]
      MSE \good{0.973}, MAE \good{0.978}};
    \node[dep] (b3) at (11.8,-1.75) {\textbf{R3}: step $\alpha=1.0$\\[1pt]
      MSE \good{0.971}, MAE \good{0.976}};
    \draw[arr] (b1) -- node[why, above] {early branch holds:\\stronger step} (b2);
    \draw[arr] (b2) -- node[why, above] {trend continues:\\full step} (b3);
    \node[head] at (0,-2.85) {\textbf{c}\enspace\textbf{Combining two partial gains}\quad
      ZafNoo, $H=192$; deployed: test MSE $-7.0\%$};
    \node[box] (c1) at (1.7,-4.1) {\textbf{R1}: wide $B_{9\text{--}12}$, $\alpha=0.5$\\[1pt]
      MSE \good{0.973}, MAE \bad{1.031}};
    \node[box] (c2) at (6.75,-3.6) {\textbf{R2}: narrower $B_{10\text{--}12}$\\[1pt]
      MSE \good{0.971}, MAE \bad{1.014}};
    \node[box] (c3) at (6.75,-4.6) {\textbf{R2}: step $\alpha=0.35$\\[1pt]
      MSE \good{0.969}, MAE \bad{1.005}};
    \node[dep] (c4) at (11.8,-4.1) {\textbf{R3}: $B_{10\text{--}12}$, $\alpha=0.35$\\[1pt]
      MSE \good{0.969}, MAE \good{0.990}};
    \draw[arr] (c1.east) -- node[why, above, sloped] {narrow} (c2.west);
    \draw[arr] (c1.east) -- node[why, below, sloped] {smaller step} (c3.west);
    \draw[arr] (c2.east) -- (c4.west);
    \draw[arr] (c3.east) -- (c4.west);
    \node[why] at (9.28,-3.32) {each lowers MAE\\only partly: combine};
  \end{tikzpicture}
  \caption{Three further patterns of revision. Each row follows the lineage of a
  deployed program. Boxes give the change to the preceding program and its
  training MSE and MAE ratios to Base (green below Base, red above; blue box:
  deployed); arrows give the reasoner's stated reason. All programs use the
  damped update on the forecast tokens, with $k=2$ unless noted.}
  \label{fig:cases}
\end{figure}

\paragraph{Further patterns of revision.}
The exchange above turns to a control that had not been measured. Other tasks
revise their programs in other ways, and Figure~\ref{fig:cases} condenses three
of them to the lineage of the deployed program. On NN5 at $H=60$ (a), the
round-1 program at the root of the lineage barely lowers MSE and raises MAE,
and the reasoner repairs this trade-off by reducing the step size. On NYSE at
$H=36$ (b), four of the five late-window programs raise MSE in the first round.
The reasoner therefore leaves the skill's late-region prior for an early window
and strengthens it round by round. On ZafNoo at $H=192$ (c), narrowing the window
and reducing the step each lower MAE only partly, and combining the two changes
brings MAE below Base. The deployed programs reduce test MSE by 7.8\%, 7.9\% and
7.0\%, respectively.

\begin{figure}[h!]
  \centering
  \definecolor{upc}{HTML}{1A7F37}\definecolor{dnc}{HTML}{B64342}
  \definecolor{rsn}{HTML}{2E3466}
  \newcommand{\better}{\textcolor{upc}{$\downarrow$}}
  \newcommand{\worse}{\textcolor{dnc}{$\uparrow$}}
  \begin{tikzpicture}[
      font=\scriptsize,
      prog/.style={draw=black!45, rounded corners=2pt, align=center,
        minimum width=2.9cm, inner sep=2.5pt, fill=white},
      q/.style={draw=rsn, fill=rsn!7, rounded corners=3pt, align=center,
        text width=5.7cm, inner sep=3pt},
      hero/.style={draw=rsn, line width=1pt, rounded corners=2pt, align=center,
        minimum width=5.9cm, inner sep=3pt, fill=white},
      arr/.style={-{Stealth[length=1.4mm]}, black!60, semithick}]
    \node[prog] (par) at (0,0)
      {\textbf{R1}: $B_{11\text{--}12}$, $\alpha=0.5$\\[1pt]
       MSE 0.943, MAE 0.986};
    \node[prog] (lo) at (-1.55,-1.15)
      {\textbf{R2}: smaller step $\alpha=0.35$\\[1pt]
       MSE 0.953\,\worse, MAE 0.981\,\better};
    \node[prog] (wi) at (1.55,-1.15)
      {\textbf{R2}: wider $B_{10\text{--}12}$\\[1pt]
       MSE 0.941\,\better, MAE 1.003\,\worse};
    \node[q] (qq) at (0,-2.35)
      {\textcolor{rsn}{\textbf{Reasoner}}: each change helps one error and hurts
       the other. Can the smaller step keep the wider window's MSE gain while
       removing its MAE cost?};
    \node[hero] (ch) at (0,-3.55)
      {\textbf{R3}: $B_{10\text{--}12}$, $\alpha=0.35$\\[1pt]
       Expected: MAE below Base, MSE below R1\\[1pt]
       Observed: MSE 0.941\,\better, MAE 0.980\,\better};
    \draw[arr] (par.south) -- (lo.north);
    \draw[arr] (par.south) -- (wi.north);
    \draw[arr] (lo.south) -- (qq.north -| lo.south);
    \draw[arr] (wi.south) -- (qq.north -| wi.south);
    \draw[arr, rsn] (qq.south) -- (ch.north);
  \end{tikzpicture}
  \caption{Evidence-guided revision (ZafNoo, $H=336$). Numbers are
  training MSE and MAE ratios to Base; arrows compare with R1
  (\textcolor[HTML]{1A7F37}{$\downarrow$} better,
  \textcolor[HTML]{B64342}{$\uparrow$} worse). All programs use $k=2$ on the
  forecast tokens.}
  \label{fig:trajectory}
\end{figure}
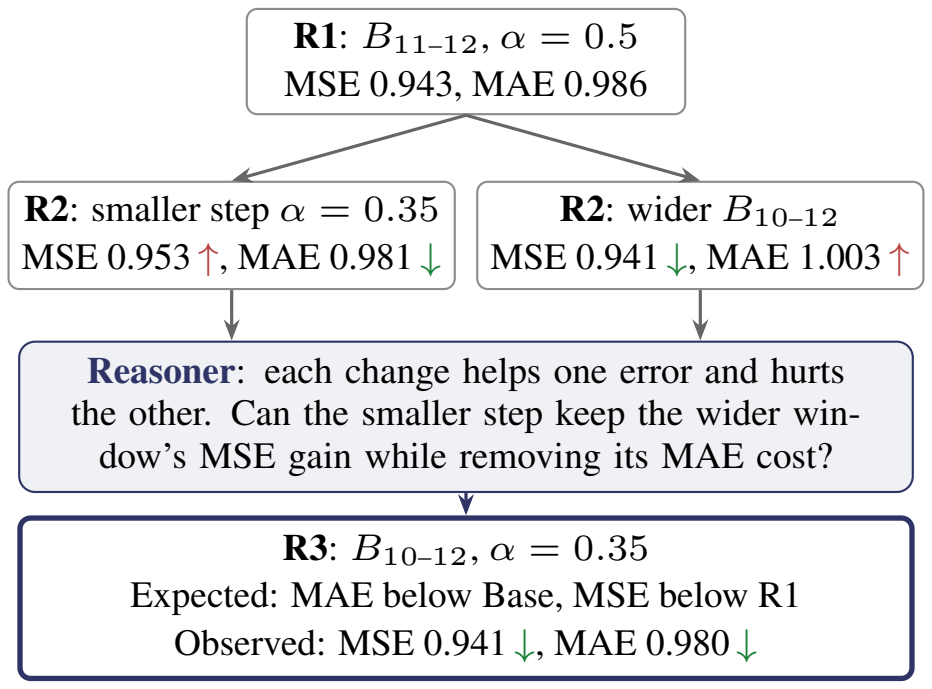

\paragraph{Feedback comparison.}
The comparison of \Secref{sec:feedback} uses two runs on all 56 tasks, separate
from the main run. Both start from the same first round: its six proposals per
task, their rationales and their measured training responses are shared
exactly. From the second round on, the run with responses receives the input
packet of Table~\ref{tab:reasoner-io} unchanged. The run without responses
receives the same packet with every measured quantity removed: the training
responses $\rho_p$, the pool diagnostics and the decision summaries. Its history still lists each earlier program with its parameters and
rationale. Both runs use the same skill, task evidence, budget, training windows
and verification rule. The run without responses continues the reasoner session
of its first round, whereas the run with responses starts a new session at the
second round, and each run was generated once.

\paragraph{Revision statistics.}
In the main run, 99\% of the 664 programs proposed in rounds 2 and 3 identify
by name the earlier program they revise, and 97\% change a single control of
it.
The control changed is most often the step size (55\%), followed by the window
(26\%), the number of steps (12\%) and the scope (5\%). In the feedback
comparison, 67\% of the later proposals with responses identify the program
they revise and 96\% change a single control of it, against 56\% and 86\%
without responses. Without responses, the reasoner also proposes fewer programs
in rounds 2 and 3 (532 against 593). The share of its proposals that raise
training MSE above Base grows from 15\% in the first round to 20\% in the
third, whereas with responses it falls to 2\%.

\section{Additional results}
\label{app:results}

\begin{figure}[h]
  \centering
  \includegraphics[width=\textwidth]{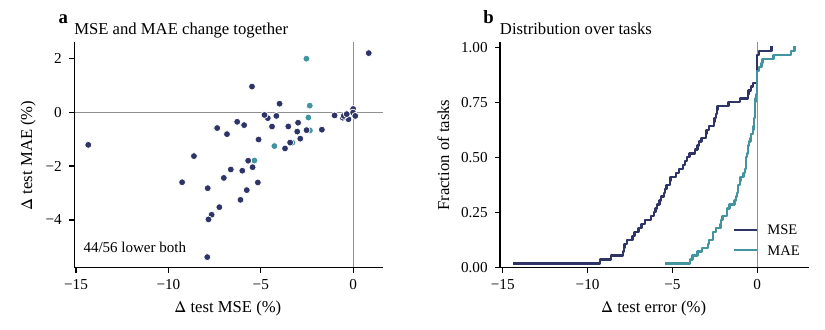}
  \caption{Task-level test outcomes. (a) Relative change in test MSE against
  test MAE for the 56 tasks, colored by the deployment decision as in
  Figure~\ref{fig:pool-deploy}d. (b) Empirical distribution of the relative
  changes over tasks.}
  \label{fig:outcomes}
\end{figure}

\paragraph{Per-task results.}
Table~\ref{tab:per-task} lists, for every task, the program selected by
verification and its cost. It also gives the relative change in test error with
respect to Base, the forecaster compute spent on allocation, and the number of
test origins. Figure~\ref{fig:outcomes} shows the same changes task by task:
MSE and MAE decrease together on 44 of the 56 tasks, and MSE decreases on 48.

{\setlength{\tabcolsep}{3.5pt}
\setlength{\LTcapwidth}{\textwidth}
\renewcommand{\arraystretch}{0.82}
\begin{longtable}{@{}>{\footnotesize}l>{\footnotesize}r>{\footnotesize}c>{\footnotesize}c>{\footnotesize}c>{\footnotesize}c>{\footnotesize}c>{\footnotesize}r>{\footnotesize}r>{\footnotesize}r>{\footnotesize}r>{\footnotesize}r@{}}
  \caption{Per-task results. Tier: S (strict) or R (relaxed); Blocks: window
  $[a,b]$ in 1-based block indices; Scope: F (forecast tokens) or A (all
  states); Cost: $\kappa/D$; $C^{F}_{\mathrm{alloc}}$ in thousands of block
  evaluations; $N$: test origins.}
  \label{tab:per-task}\\
  \toprule
  Dataset & $H$ & Tier & Blocks & $k$ & $\alpha$ & Scope & Cost & $\Delta$MSE (\%) &
  $\Delta$MAE (\%) & $C^{F}_{\mathrm{alloc}}$ & $N$ \\
  \midrule
  \endfirsthead
  \toprule
  Dataset & $H$ & Tier & Blocks & $k$ & $\alpha$ & Scope & Cost & $\Delta$MSE (\%) &
  $\Delta$MAE (\%) & $C^{F}_{\mathrm{alloc}}$ & $N$ \\
  \midrule
  \endhead
  \bottomrule
  \endfoot
AQShunyi & 96 & R & 11--12 & 2 & 0.65 & F & 1.17 & $-3.29$ & $-1.13$ & 7.8 & 6{,}918 \\
 & 192 & S & 10--12 & 2 & 0.35 & F & 1.25 & $-3.41$ & $-1.13$ & 5.3 & 6{,}822 \\
 & 336 & S & 10--12 & 3 & 0.5 & F & 1.50 & $-5.90$ & $-0.48$ & 5.3 & 6{,}678 \\
 & 720 & S & 10--12 & 3 & 0.5 & F & 1.50 & $-6.28$ & $-0.36$ & 5.1 & 6{,}294 \\
\addlinespace[2pt]
AQWan & 96 & S & 10--12 & 2 & 0.5 & F & 1.25 & $-3.03$ & $-0.72$ & 8.3 & 6{,}918 \\
 & 192 & S & 9--12 & 2 & 0.65 & F & 1.33 & $-3.51$ & $-0.53$ & 5.6 & 6{,}822 \\
 & 336 & S & 10--12 & 3 & 0.5 & F & 1.50 & $-4.62$ & $-0.22$ & 5.5 & 6{,}678 \\
 & 720 & S & 9--12 & 3 & 0.5 & F & 1.67 & $-3.98$ & $+0.32$ & 5.7 & 6{,}294 \\
\addlinespace[2pt]
Covid-19 & 24 &  & Base &  &  &  & 1.00 & $0.00$ & $0.00$ & 6.3 & 256 \\
 & 36 &  & Base &  &  &  & 1.00 & $0.00$ & $0.00$ & 5.6 & 244 \\
 & 48 &  & Base &  &  &  & 1.00 & $0.00$ & $0.00$ & 5.6 & 232 \\
 & 60 & S & 3--4 & 2 & 0.5 & F & 1.17 & $+0.00$ & $+0.12$ & 5.3 & 220 \\
\addlinespace[2pt]
CzeLan & 96 & S & 3 & 2 & 0.5 & F & 1.08 & $-0.01$ & $-0.01$ & 7.1 & 3{,}892 \\
 & 192 & R & 12 & 2 & 0.5 & F & 1.08 & $-2.42$ & $-0.20$ & 7.2 & 3{,}796 \\
 & 336 &  & Base &  &  &  & 1.00 & $0.00$ & $0.00$ & 5.7 & 3{,}652 \\
 & 720 & S & 12 & 3 & 0.35 & F & 1.17 & $-4.15$ & $-0.14$ & 4.7 & 3{,}268 \\
\addlinespace[2pt]
ETTh1 & 96 &  & Base &  &  &  & 1.00 & $0.00$ & $0.00$ & 7.3 & 2{,}785 \\
 & 192 & S & 11--12 & 2 & 0.5 & A & 1.17 & $-2.52$ & $-0.67$ & 5.6 & 2{,}689 \\
 & 336 & R & 11--12 & 2 & 0.45 & A & 1.17 & $-2.34$ & $-0.68$ & 6.2 & 2{,}545 \\
 & 720 & R & 12 & 2 & 0.85 & F & 1.08 & $-2.53$ & $+1.99$ & 3.8 & 2{,}161 \\
\addlinespace[2pt]
ETTh2 & 96 & S & 10--12 & 2 & 0.35 & A & 1.25 & $-0.56$ & $-0.20$ & 7.8 & 2{,}785 \\
 & 192 & S & 11--12 & 4 & 0.45 & F & 1.50 & $-0.25$ & $-0.26$ & 5.4 & 2{,}689 \\
 & 336 & S & 11--12 & 3 & 0.4 & F & 1.33 & $+0.11$ & $-0.14$ & 5.0 & 2{,}545 \\
 & 720 & S & 11--12 & 2 & 0.5 & A & 1.17 & $-1.69$ & $-0.65$ & 4.1 & 2{,}161 \\
\addlinespace[2pt]
ETTm1 & 96 & S & 11--12 & 2 & 0.5 & A & 1.17 & $-2.86$ & $-0.98$ & 8.0 & 11{,}425 \\
 & 192 & R & 10--12 & 2 & 0.5 & A & 1.25 & $-4.26$ & $-1.26$ & 8.1 & 11{,}329 \\
 & 336 & S & 11--12 & 2 & 0.5 & A & 1.17 & $-3.69$ & $-1.35$ & 8.1 & 11{,}185 \\
 & 720 & R & 11--12 & 2 & 0.5 & A & 1.17 & $-5.35$ & $-1.79$ & 8.4 & 10{,}801 \\
\addlinespace[2pt]
ETTm2 & 96 & R & 12 & 3 & 0.5 & F & 1.17 & $-2.35$ & $+0.25$ & 8.2 & 11{,}425 \\
 & 192 & S & 11--12 & 3 & 0.25 & F & 1.33 & $-2.98$ & $-0.39$ & 6.6 & 11{,}329 \\
 & 336 & S & 9--12 & 3 & 0.25 & F & 1.67 & $-5.68$ & $-1.80$ & 6.0 & 11{,}185 \\
 & 720 & S & 10--12 & 3 & 0.25 & F & 1.50 & $-5.44$ & $-2.04$ & 6.2 & 10{,}801 \\
\addlinespace[2pt]
NN5 & 24 & S & 10--12 & 2 & 0.4 & F & 1.25 & $-5.16$ & $-2.61$ & 4.8 & 136 \\
 & 36 & S & 10--12 & 2 & 0.4 & F & 1.25 & $-5.76$ & $-2.89$ & 3.7 & 124 \\
 & 48 & S & 9--12 & 2 & 0.35 & F & 1.33 & $-7.66$ & $-3.81$ & 2.8 & 112 \\
 & 60 & S & 9--12 & 2 & 0.35 & F & 1.33 & $-7.83$ & $-3.98$ & 2.3 & 100 \\
\addlinespace[2pt]
NYSE & 24 & S & 9--12 & 3 & 0.5 & F & 1.67 & $+0.84$ & $+2.20$ & 5.3 & 226 \\
 & 36 & S & 2--4 & 3 & 1 & F & 1.50 & $-7.90$ & $-5.38$ & 5.3 & 214 \\
 & 48 & S & 11--12 & 3 & 0.7 & F & 1.33 & $-7.24$ & $-3.53$ & 5.5 & 202 \\
 & 60 & S & 11--12 & 3 & 0.5 & F & 1.33 & $-6.10$ & $-3.25$ & 4.8 & 190 \\
\addlinespace[2pt]
Weather & 96 & S & 11--12 & 3 & 0.35 & F & 1.33 & $-7.36$ & $-0.59$ & 5.9 & 10{,}445 \\
 & 192 & S & 11 & 3 & 0.35 & F & 1.17 & $-1.01$ & $-0.12$ & 7.7 & 10{,}349 \\
 & 336 & S & 10--12 & 2 & 0.5 & F & 1.25 & $-8.62$ & $-1.63$ & 6.4 & 10{,}205 \\
 & 720 & S & 10--12 & 3 & 0.45 & F & 1.50 & $-14.33$ & $-1.21$ & 5.3 & 9{,}821 \\
\addlinespace[2pt]
Wike2000 & 24 & S & 9--12 & 2 & 0.5 & F & 1.33 & $-5.47$ & $+0.95$ & 4.4 & 136 \\
 & 36 & S & 11--12 & 3 & 0.7 & F & 1.33 & $-6.83$ & $-0.81$ & 3.7 & 124 \\
 & 48 & S & 11--12 & 3 & 0.5 & A & 1.33 & $-4.80$ & $-0.10$ & 2.7 & 112 \\
 & 60 & S & 11--12 & 4 & 0.5 & F & 1.50 & $-4.39$ & $-0.53$ & 2.3 & 100 \\
\addlinespace[2pt]
Wind & 96 & S & 2--4 & 2 & 0.65 & F & 1.25 & $-0.51$ & $-0.14$ & 8.1 & 9{,}640 \\
 & 192 & S & 2--4 & 2 & 0.6 & F & 1.25 & $-0.35$ & $-0.07$ & 8.4 & 9{,}544 \\
 & 336 & S & 10--12 & 3 & 0.4 & F & 1.50 & $-6.00$ & $-2.17$ & 6.6 & 9{,}400 \\
 & 720 & S & 10--12 & 3 & 0.75 & F & 1.50 & $-6.62$ & $-2.13$ & 5.1 & 9{,}016 \\
\addlinespace[2pt]
ZafNoo & 96 & S & 11--12 & 2 & 0.5 & A & 1.17 & $-5.12$ & $-1.01$ & 5.0 & 3{,}750 \\
 & 192 & S & 10--12 & 2 & 0.35 & F & 1.25 & $-7.00$ & $-2.44$ & 5.2 & 3{,}654 \\
 & 336 & S & 10--12 & 2 & 0.35 & F & 1.25 & $-7.87$ & $-2.82$ & 4.6 & 3{,}510 \\
 & 720 & S & 11--12 & 2 & 0.5 & F & 1.17 & $-9.26$ & $-2.60$ & 4.5 & 3{,}126 \\
\end{longtable}
}

\paragraph{Horizons and deployed programs.}
Table~\ref{tab:horizon} breaks the results down by the position of the horizon
within each dataset. The mean reduction in MSE grows from the shortest to the
longest horizon, together with the cost, and every dataset deploys a program at
its longest horizon. Table~\ref{tab:programs} summarizes the structure of the 51
programs deployed in place of Base (\Secref{sec:where}). Most end at the final
block, span two or three blocks and use a step size below 1, yet the 51 tasks
use 37 distinct programs.

\begin{table}[h]
  \caption{Results by horizon position within each dataset (1: shortest; 4:
  longest), over the 14 datasets.}
  \label{tab:horizon}
  \centering
  \small
  \begin{tabular}{@{}lrrccr@{}}
    \toprule
    Position & $\Delta$MSE (\%) & $\Delta$MAE (\%) & MSE improved & Non-Base & Cost \\
    \midrule
1 & $-2.49$ & $-0.29$ & 11/14 & 12/14 & 1.22 \\
2 & $-3.44$ & $-1.15$ & 13/14 & 13/14 & 1.26 \\
3 & $-4.59$ & $-1.34$ & 11/14 & 12/14 & 1.31 \\
4 & $-5.57$ & $-1.16$ & 13/14 & 14/14 & 1.34 \\
    \bottomrule
  \end{tabular}
\end{table}

\begin{table}[h]
  \caption{Structure of the 51 deployed programs.}
  \label{tab:programs}
  \centering
  \small
  \begin{tabular}{@{}lr@{}}
    \toprule
    Property & Programs \\
    \midrule
Window ends at the final block & 45/51 \\
Window starts within the first four blocks & 5/51 \\
Window width 1 block & 6/51 \\
Window width 2--3 blocks & 38/51 \\
Window width 4 blocks & 7/51 \\
Steps $k=2$ & 28/51 \\
Steps $k=3$ & 21/51 \\
Steps $k=4$ & 2/51 \\
Step size $\alpha<1$ & 50/51 \\
Forecast-only write-back & 41/51 \\
Skipped blocks & 0/51 \\
\midrule
Distinct programs & 37 \\
Distinct programs, step size ignored & 18 \\
Distinct block windows & 8 \\
Largest number of tasks sharing a program & 6 \\
    \bottomrule
  \end{tabular}
\end{table}

\paragraph{Tasks without a test gain.}
For completeness, Table~\ref{tab:no-help} lists the eight tasks on which the
deployed decision does not lower test MSE. Five of them keep Base because no
candidate meets the verification limits, although the best program in each
pool lowers training MSE by 4\% to 12\%; on these tasks the policy spends no
extra computation, as intended (\Secref{sec:verification}). On the other three
tasks, the admitted program changes test MSE by at most 0.84\%.

\begin{table}[h]
  \caption{Tasks without a test gain.
  Training: lowest training MSE ratio in the pool. Verification: MSE ratio of
  the deployed program or, for Base, the lowest among the verified programs.}
  \label{tab:no-help}
  \centering
  \small
  \begin{tabular}{@{}lrlccrr@{}}
    \toprule
    Dataset & $H$ & Decision & Training & Verification & $\Delta$MSE (\%) &
    $\Delta$MAE (\%) \\
    \midrule
    Covid-19 & 24 & Base & 0.881 & 1.001 & $0.00$ & $0.00$ \\
    Covid-19 & 36 & Base & 0.876 & 1.001 & $0.00$ & $0.00$ \\
    Covid-19 & 48 & Base & 0.914 & 1.000 & $0.00$ & $0.00$ \\
    CzeLan & 336 & Base & 0.938 & 0.997 & $0.00$ & $0.00$ \\
    ETTh1 & 96 & Base & 0.960 & 1.002 & $0.00$ & $0.00$ \\
    \addlinespace[2pt]
    Covid-19 & 60 & Strict & 0.922 & 0.999 & $+0.00$ & $+0.12$ \\
    ETTh2 & 336 & Strict & 0.982 & 0.973 & $+0.11$ & $-0.14$ \\
    NYSE & 24 & Strict & 0.924 & 0.899 & $+0.84$ & $+2.20$ \\
    \bottomrule
  \end{tabular}
\end{table}

\paragraph{Reasoning effort.}
Table~\ref{tab:sol-high} compares GPT-5.6 Sol with its reasoning effort set to
low, as in the main run, and to high. All other settings, including the
forecaster, program space, proposal budget and verification rule, match the
main run. The comparison covers the 52 tasks of the
13 datasets that both settings cover, under the strict verification tier. The two settings reach nearly the same accuracy through
different programs. Where both deploy a program, they share the block window on
20 of 39 tasks and the full program on only 4. Yet on the 35 tasks with
different programs, their per-task changes in test MSE agree closely (Spearman
$\rho=0.84$). Recursive inference therefore does not converge on one policy for
a task; most tasks admit several programs of similar value, and either
setting finds one of them.

\begin{table}[h]
  \caption{Low versus high reasoning effort under the strict tier.}
  \label{tab:sol-high}
  \centering
  \small
  \begin{tabular}{@{}lcc@{}}
    \toprule
    & Low effort & High effort \\
    \midrule
Tasks compared & \multicolumn{2}{c}{52} \\
Mean $\Delta$MSE (\%) & $-3.30$ & $-3.35$ \\
Mean $\Delta$MAE (\%) & $-0.94$ & $-0.98$ \\
Tasks deploying a program & 40 & 40 \\
\midrule
Same deploy-or-retain decision & \multicolumn{2}{c}{50/52} \\
Same block window, both deploying & \multicolumn{2}{c}{20/39} \\
Same program, both deploying & \multicolumn{2}{c}{4/39} \\
$\Delta$MSE agreement, different programs & \multicolumn{2}{c}{$\rho=0.84$ ($n=35$)} \\
    \bottomrule
  \end{tabular}
\end{table}

\section{Mechanism analysis}
\label{app:mechanism}

\paragraph{Setup.}
For each of the 51 deployed programs (Figure~\ref{fig:mechanism}b--d), Base and the program run on the same
training-segment windows of their task, 1{,}320 windows in total and 7 to
32 per task, through the unmodified execution code. Forward hooks record the
state after every encoder block, the iterates $z^{(j)}$ of the window and the
attention weights, which are recomputed from the queries and keys of each
attention layer. The hooks leave every prediction unchanged, loop and Base
states agree exactly before the window, and the recomputed attention
reproduces the layer outputs to within $1.4\times10^{-5}$.

\paragraph{Relative update (Figure~\ref{fig:mechanism}a).}
For block $B_i$ with input state $h$, the relative update of a token is
$\|B_i(h)-h\|/\|h\|$. It is averaged over the forecast or the context tokens
and over the windows of a task, in the ordinary forward pass. The panel includes tasks that keep Base and reports the median and interquartile range across 52 tasks from 13 of the 14 datasets, with 7 to 16 training windows per task.

\paragraph{Attention on the revisit (Figure~\ref{fig:mechanism}b).}
Queries are the forecast tokens. For each block of the window, we compare the
attention of its first pass with that of its last revisit on the same window,
for time attention over the token sequence and for group attention across the
series of a task. The entropy of each query's attention distribution is
averaged over queries, heads and windows. Both entropies rise in all 45 tasks
whose window ends at the final block, by a median of 0.43 nats over time and
0.19 nats across series. Over time, the share of attention on the most recent
context patch falls in all 45 tasks, and across series, the attention of a
series to itself falls in all 45.

\paragraph{Geometry of the displacement (Figure~\ref{fig:mechanism}c).}
Let $x$ be the state entering the window, $g=F(x)-x$ the update of one ordinary
pass and $e$ the loop's displacement of a forecast token from $x$. Its
along-$g$ part is $\gamma g$ with $\gamma=\langle e,g\rangle/\|g\|^2$, and its
off-$g$ part is $r=e-\gamma g$, which is orthogonal to $g$. Rescaling the
one-pass update produces only states $x+\gamma g$, on the line through $x$ and
$F(x)$. Averaged over the forecast tokens and windows of a task, $\gamma$
follows the damped schedule $1-(1-\alpha)^k$ with Spearman $\rho=0.95$, and
$\|r\|/\|g\|$ is positive in all 51 tasks, with a median of 0.19 and an
interquartile range of 0.14 to 0.30.

\paragraph{Reproducing the forecast change (Figure~\ref{fig:mechanism}d).}
Each part is written back in place of the window's output in the same way as
the program, and the remaining blocks and the output head then run unchanged.
The along-$g$ part gives the state $x+\gamma g$, and the off-$g$ part gives
Base plus $r$. For a variant with forecast $\hat y_v$, the share of the loop's
forecast change it reproduces is
$R=1-\|\hat y_{\mathrm{loop}}-\hat y_v\|/\|\hat y_{\mathrm{loop}}-\hat y_{\mathrm{Base}}\|$,
with norms taken over all windows of a task. $R=1$ reproduces the loop's
forecast exactly, and $R=0$ is no closer than Base. The median of $R$ is $-0.01$
for the along-$g$ part and $0.74$ for the off-$g$ part. Rescaling with the
single $\gamma$ that minimizes training MSE on a grid from 0 to 2 reproduces a
median of only 2\%, so no rescaling of the one-pass update recovers the loop's
effect on the forecast.

\subsection{Forecast corrections and the position of the repeated blocks}
\label{app:forecast-corrections}

First, we examine which changes in the forecasts are responsible for the improvements.
Across the 56 tasks, we analyze the selected forecasts on 16 test origins per task. We orthogonally decompose
the forecast correction (Loop minus Base) into interpretable components and
evaluate each component by adding it separately to the Base forecast.
Level (constant shift) and trend (slope change) account for 61.5\% and 14.1\%
of the net macro MSE gain, respectively, totaling 75.6\%. A harmonic at a
frequency estimated from training contributes 3.0\%. The remaining changes
contribute 21.4\% and may include curvature, local adjustments and other frequencies.

Second, we check how these forecast corrections differ depending on where blocks
are repeated. Looping adjusts both periodic amplitude and peak timing, with
amplitude changes occurring in both directions. Across 41 matched pairs of
beneficial programs from 1{,}000 reasoner proposals, early repetition increases
the fitted periodic amplitude in 31.1\% of channel forecasts and decreases it
in 64.5\%. At late positions, the corresponding rates are 12.9\% and 82.9\%,
with approximately 4\% unchanged at either position. These rates are averaged
equally across datasets. Later repetition also produces larger shifts in the
timing of fitted periodic peaks and troughs relative to Base, with mean
absolute phase changes of 0.14 versus 0.04 radians.

Third, we check whether the relative benefit of early and late repetition is
related to properties of the input series. Across eight datasets with 512-step
histories, higher historical absolute cross-channel correlation is associated
with a larger benefit of late over early repetition in calibrating the forecast
level (Spearman rank correlation 0.67). Omitting each dataset in turn preserves
the positive association. We leave a more systematic study of block position
to future work.

\paragraph{Changes in scale.}
We analyze the 56 Chronos-2 tasks with Sol, averaging four horizons within
each of 14 datasets. We measure variability by the median absolute deviation
(MAD) from the segment median. Scale change is the absolute log ratio of MAD
between two recent segments of a training history. Its Spearman correlations
are 0.486 with additional encoder-block executions, 0.310 with full-test MSE
reduction and 0.411 with MAE reduction relative to Base.

On NYSE, the ADF and KPSS diagnostics support unit-root nonstationarity in
all five channels. The selected programs average 17.5 block executions versus
12 for Base and reduce full-test MSE by 5.10\%, averaged across four horizons.
On Weather, for forecasts 720 steps ahead, the reasoner proposed one
additional pass through the last three encoder blocks, increasing total block
executions from 15 to 18. Verification selected this program, which reduced
full-test MSE by 14.33\% relative to Base.

\section{Allocation cost}
\label{app:cost}

\paragraph{Allocation compute.}
With $n_{\mathrm{tr}}$ training and $n_{\mathrm{va}}$ verification windows, the
forecaster compute spent on allocation for a task is
\[
  C^{F}_{\mathrm{alloc}}=n_{\mathrm{tr}}\Bigl(D+\sum_{p\in\mathcal P_{\mathrm{pool}}}\kappa(p)\Bigr)
  +n_{\mathrm{va}}\Bigl(D+\sum_{p\in\mathcal P_{\mathrm{ver}}}\kappa(p)\Bigr),
\]
where $\mathcal P_{\mathrm{pool}}$ is the candidate pool and
$\mathcal P_{\mathrm{ver}}$ the candidates evaluated during verification; each
program and Base are evaluated once per phase. On the reasoner's side, the input
packet of Table~\ref{tab:reasoner-io} grows with the history, from about
$7\times10^{3}$ tokens per task in the first round to about $1.7\times10^{4}$
and $3.1\times10^{4}$ in the next two. The response stays at about
$1.3\times10^{3}$ tokens per round, so a task needs about $5\times10^{4}$ input
and $4\times10^{3}$ response tokens in total.

\begin{figure}[h!]
  \centering
  \includegraphics[width=0.6\textwidth]{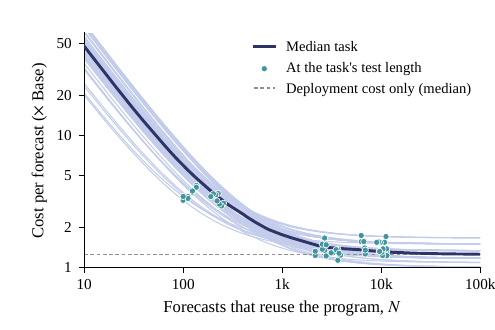}
  \caption{Amortization of the allocation cost. Cost per forecast as a function
  of the number of forecasts $N$ that reuse the selected program. Thin lines: individual tasks; thick line: median
  task; points: each task's test length; dashed line: median deployment cost
  without allocation.}
  \label{fig:amortization}
\end{figure}

\paragraph{Amortization.}
Allocation is paid once per task and then shared by every forecast that reuses
the selected program. Over $N$ forecasts, the cost per forecast relative to
Base is $\bigl(\kappa(\hat p_\tau)+C^{F}_{\mathrm{alloc}}/N\bigr)/D$
(Equation~\ref{eq:amortized}). Figure~\ref{fig:amortization} shows this cost as
a function of $N$ for all 56 tasks, together with its value at each task's
test length. Allocation costs a median of 5{,}570 block evaluations per task.
Its share per forecast falls below the deployment cost itself once a program
serves about 350 forecasts, in the median task. Over the test periods, the
median task adds 0.12 times Base per forecast. Tasks with short test periods,
such as the four daily datasets with 100 to 256 test origins, carry a larger
share. They raise the mean over tasks to 1.98 times Base, and the per-task values
are listed in Table~\ref{tab:per-task}.

\clearpage
\section{The Chronos-2 skill}
\label{app:skill}

The skill is a fixed text that the reasoner receives in every round
(Table~\ref{tab:reasoner-io}). It follows the allocation questions of the
program space (\Secref{sec:compute-programs}) and states, for each of them, what an
intervention means, which effects are plausible and which observations are
informative. It does not assign programs to tasks, and
Table~\ref{tab:skill} summarizes its components and the guidance each
provides.

\begin{table}[h!]
  \caption{Components of the Chronos-2 skill and the guidance each provides.}
  \label{tab:skill}
  \centering
  \small
  \renewcommand{\arraystretch}{1.1}
  \begin{tabular}{@{}L{0.25\textwidth}L{0.69\textwidth}@{}}
    \toprule
    Component & Guidance \\
    \midrule
    Operator semantics & What each control does and costs: the window input as
    the starting state, what $k$ counts, the setting that reproduces Base, and
    why a small step size is not automatically safe \\
    Placement prior & Test a bounded late-region repair first, always paired
    with an alternative outside that region; the prior does not rank exact
    windows \\
    Conditional association & When recent volatility changes strongly across
    training contexts, include a shallower or narrower alternative before
    extrapolating to deeper or wider recurrence \\
    Objective distinction & Read MSE and MAE, and each part of the training
    period, separately; compare step sizes only at matched windows, depths and
    scopes \\
    First-round design & Pose a few separable contrasts within the budget:
    narrow against wide, preserving against rewriting context, and a matched
    step-size bracket \\
    Later-round design & For each proposal, name the unresolved question, the
    measured parent, the changed control, the expected response, a competing
    explanation and the outcome that would refute it \\
    Reading principles & Compare with the measured parent rather than Base;
    scope and strength interact; win counts, magnitudes and objectives can
    disagree; unsuccessful directions are informative; past concentration of
    proposals is not evidence of optimality \\
    Output format & Admissible parameters and the fields of each proposal and
    decision summary \\
    \bottomrule
  \end{tabular}
\end{table}

Throughout, the skill frames its content as hypotheses and checks rather than
rules. It tells the reasoner which questions are worth asking and how to read
the answers, while the task's measured responses decide which hypotheses hold and verification on later windows decides whether
a resulting program is deployed (\Secref{sec:verification}).

\clearpage
\section{Choosing programs on Chronos-2 and Timestral}
\label{app:search-transfer}

\subsection{Searching over the same programs on Chronos-2}
\label{app:search-baselines}

We compare ways of proposing programs on 15 datasets with four horizons each.
All methods search over the same choices of block range, repetition count,
solver and update strength. Each has a budget of 18 candidate evaluations
per task and uses the same verification rule and test protocol.

Uniform random search samples the parameters without feedback. The
Tree-structured Parzen Estimator (TPE) uses previously evaluated candidates to
suggest further choices \citep{DBLP:conf/nips/BergstraBBK11}. Differential
evolution (DE) mutates and recombines parameter vectors \citep{DBLP:journals/jgo/StornP97}.
Our Monte Carlo tree search (MCTS) baseline uses Upper Confidence Bounds
applied to Trees (UCT) to guide the exploration of parameter choices
\citep{DBLP:conf/ecml/KocsisS06}.
The adaptive searches receive training MSE as feedback. We also replace the
API reasoner with a locally run Qwen3-4B-Thinking-2507 or
DeepSeek-R1-0528-Qwen3-8B, keeping the model description, task information
and feedback from the \smash[b]{training} windows.

\begin{table}[htbp]
  \caption{Choosing programs for Chronos-2 on 60 tasks. $\Delta$ is the mean
  task-level percentage change relative to Base. B/T/W counts tasks with
  lower, equal or higher error than Base. API models use low reasoning effort.}
  \label{tab:search-baselines}
  \centering
  \small
  \begin{tabular}{llrrrr}
    \toprule
    & & \multicolumn{2}{c}{MSE} & \multicolumn{2}{c}{MAE} \\
    \cmidrule(lr){3-4} \cmidrule(l){5-6}
    Type & Method & $\Delta$ (\%) & B/T/W & $\Delta$ (\%) & B/T/W \\
    \midrule
    Local & Qwen4B & $-3.00$ & 48/7/5 & $-0.71$ & 36/7/17 \\
    Local & DeepSeek8B & $-1.42$ & 50/7/3 & $+0.15$ & 37/7/16 \\
    API & Luna-low & $-3.36$ & 46/3/11 & $-0.72$ & 40/3/17 \\
    API & Sol-low & $-4.15$ & 53/4/3 & $-0.94$ & 48/4/8 \\
    API & Terra-low & $-3.78$ & 49/7/4 & $-0.80$ & 40/7/13 \\
    Search & Uniform & $+0.001$ & 17/29/14 & $+1.41$ & 5/29/26 \\
    Search & TPE & $-1.14$ & 28/23/9 & $+0.69$ & 16/23/21 \\
    Search & DE & $-0.43$ & 25/23/12 & $+1.14$ & 15/23/22 \\
    Search & MCTS & $-1.97$ & 33/18/9 & $+0.54$ & 19/18/23 \\
    \bottomrule
  \end{tabular}
  \par\smallskip
  {\footnotesize For Qwen4B, we count the generation failure on ETTh1 ($H=336$) as a tie with Base.\par}
\end{table}

Sol improves MSE on 53 of the 60 tasks, compared with 33 for MCTS
(Table~\ref{tab:search-baselines}). With the local Qwen model, the mean
reductions in MSE and MAE are 3.00\% and 0.71\%, respectively.

\clearpage
\subsection{Applying recursive inference to Timestral-209M}
\label{app:timestral}

Timestral-209M \citep{petralia2026timestral} encodes the history causally
and separates prediction tokens from context representations. We use its
complete Transformer blocks as the units to revisit, keeping their attention
and feed-forward operations unchanged. Given the block structure and task
information, Claude Haiku 5.5 proposes programs and uses their measured
errors on training windows to revise its proposals. All forecaster weights
remain frozen.

\begin{table}[htbp]
  \caption{Timestral-209M with Claude Haiku 5.5 on 48 tasks. Each row averages
  four horizons. $\Delta$ denotes percentage change relative to Base. The
  last row averages the percentage changes over the 12 datasets.}
  \label{tab:timestral-transfer}
  \centering
  \small
  \begin{tabular}{lrrrrrr}
    \toprule
    & \multicolumn{3}{c}{MSE} & \multicolumn{3}{c}{MAE} \\
    \cmidrule(lr){2-4} \cmidrule(l){5-7}
    Dataset & Base & RI & $\Delta$ (\%) & Base & RI & $\Delta$ (\%) \\
    \midrule
    Covid-19 & 2.793 & 1.463 & $-47.63$ & 0.041 & 0.039 & $-3.24$ \\
    ETTh1 & 0.400 & 0.400 & $-0.08$ & 0.402 & 0.402 & $+0.03$ \\
    ETTh2 & 0.344 & 0.340 & $-1.15$ & 0.369 & 0.370 & $+0.10$ \\
    ETTm1 & 0.378 & 0.356 & $-5.83$ & 0.362 & 0.358 & $-1.16$ \\
    ETTm2 & 0.269 & 0.267 & $-0.46$ & 0.302 & 0.303 & $+0.56$ \\
    ILI & 1.595 & 1.592 & $-0.20$ & 0.765 & 0.765 & $+0.03$ \\
    NASDAQ & 0.933 & 0.913 & $-2.13$ & 0.650 & 0.648 & $-0.35$ \\
    NN5 & 0.673 & 0.672 & $-0.10$ & 0.548 & 0.548 & $-0.01$ \\
    NYSE & 0.442 & 0.436 & $-1.26$ & 0.410 & 0.405 & $-1.40$ \\
    PEMS08 & 0.495 & 0.437 & $-11.74$ & 0.438 & 0.404 & $-7.84$ \\
    Wind & 1.146 & 1.143 & $-0.26$ & 0.735 & 0.735 & $-0.03$ \\
    ZafNoo & 0.521 & 0.517 & $-0.84$ & 0.409 & 0.411 & $+0.35$ \\
    \midrule
    Average &  &  & $-5.97$ &  &  & $-1.08$ \\
    \bottomrule
  \end{tabular}
\end{table}

MSE decreases on all 12 datasets (Table~\ref{tab:timestral-transfer}).
The mean reduction is 5.97\% overall and 2.19\% without Covid-19.
On eight tasks we also compare Haiku and Sonnet under the same proposal
budget and verification procedure (Table~\ref{tab:timestral-reasoners}).
The mean reductions in MSE and MAE are 13.77\% and 2.53\% with Haiku
and 14.52\% and 3.00\% with Sonnet.

\begin{table}[htbp]
  \caption{Haiku and Sonnet on the same eight Timestral-209M tasks.
  $H$ is the forecast horizon. Parentheses give the percentage change
  relative to Base.}
  \label{tab:timestral-reasoners}
  \centering
  \footnotesize
  \setlength{\tabcolsep}{1.6pt}
  \begin{tabular}{@{}lrrrrrrr@{}}
    \toprule
    & & \multicolumn{3}{c}{MSE} & \multicolumn{3}{c}{MAE} \\
    \cmidrule(lr){3-5} \cmidrule(l){6-8}
    Dataset & $H$ & Base & Haiku & Sonnet & Base & Haiku & Sonnet \\
    \midrule
    Covid-19 & 24 & 1.7141 & 1.1007 ($-35.79$\%) & 1.1007 ($-35.79$\%) & 0.0294 & 0.0286 ($-2.50$\%) & 0.0286 ($-2.50$\%) \\
    Covid-19 & 48 & 3.1404 & 1.5533 ($-50.54$\%) & 1.5224 ($-51.52$\%) & 0.0442 & 0.0423 ($-4.29$\%) & 0.0420 ($-5.09$\%) \\
    ETTh1 & 96 & 0.3544 & 0.3541 ($-0.08$\%) & 0.3507 ($-1.03$\%) & 0.3673 & 0.3691 ($+0.50$\%) & 0.3683 ($+0.29$\%) \\
    ETTh1 & 336 & 0.4192 & 0.4223 ($+0.73$\%) & 0.4159 ($-0.81$\%) & 0.4119 & 0.4116 ($-0.08$\%) & 0.4159 ($+0.96$\%) \\
    PEMS08 & 96 & 0.3292 & 0.2959 ($-10.12$\%) & 0.2875 ($-12.67$\%) & 0.3517 & 0.3403 ($-3.23$\%) & 0.3268 ($-7.07$\%) \\
    PEMS08 & 336 & 0.5509 & 0.4791 ($-13.04$\%) & 0.4791 ($-13.04$\%) & 0.4599 & 0.4133 ($-10.12$\%) & 0.4133 ($-10.12$\%) \\
    Wind & 96 & 0.8785 & 0.8785 ($0.00$\%) & 0.8785 ($0.00$\%) & 0.5979 & 0.5979 ($0.00$\%) & 0.5979 ($0.00$\%) \\
    Wind & 720 & 1.3774 & 1.3596 ($-1.29$\%) & 1.3596 ($-1.29$\%) & 0.8466 & 0.8424 ($-0.50$\%) & 0.8424 ($-0.50$\%) \\
    \bottomrule
  \end{tabular}
\end{table}
\FloatBarrier

\end{document}